\pdfoutput=1
\documentclass[letterpaper,journal]{IEEEtran}
\usepackage{amsmath,amssymb,amsfonts}
\usepackage{array}
\usepackage{booktabs}
\usepackage{tabularx}
\usepackage{textcomp}
\usepackage{stfloats}
\usepackage{url}
\usepackage{graphicx}
\usepackage{cite}

\newcolumntype{Y}{>{\centering\arraybackslash}X}
\begin{document}

\title{AR-PFlowAD: Anchor-Guided Residual Modeling via Parallel Flows for 3D Anomaly Detection}

\author{Aihua Mao and Ziyu Gong%
\thanks{A. Mao and Z. Gong are with the School of Computer Science and Engineering, South China University of Technology, Guangzhou, China (e-mail: ahmao@scut.edu.cn; csguiyumu@mail.scut.edu.cn).}%
\thanks{Corresponding author: Aihua Mao.}}

\markboth{Preprint}%
{Mao and Gong: AR-PFlowAD}

\maketitle

\begin{abstract}
Industrial point cloud anomaly detection aims to identify anomalous objects and localize defects by learning a model of normality from normal samples. Existing methods often rely on point cloud encoders pretrained on general-purpose datasets. However, the domain gap between pretraining data and industrial point clouds can limit the suitability of these encoders for anomaly detection. To address this issue, we propose AR-PFlowAD, an anchor-guided residual modeling framework with parallel conditional flows. At fixed reference anchors, AR-PFlowAD organizes signed surface residuals into complementary local residual and contextual contrast distributions, which capture both surface deviations and inconsistency with surrounding regions. Two position-aware parallel conditional flows model each distribution given the other, capturing location-dependent normal patterns. Moreover, we adopt an observation-aware score rectifier to suppress false alarms caused by scan noise and alignment errors while preserving sensitivity to defects. On Real3D-AD and Anomaly-ShapeNet, AR-PFlowAD achieves object-level AUROCs of 85.8\% and 94.5\% and point-level AUROCs of 94.1\% and 96.4\%, respectively, attaining state-of-the-art performance on both datasets.
\end{abstract}

{\renewcommand{\abstractname}{Note to Practitioners}
\begin{abstract}
Spotting geometric flaws on manufactured parts is essential for quality control in precision industries that rely on 3D scanning. Our method, AR-PFlowAD, requires only normal product samples for training. During inspection, each scanned part is aligned to a normal reference, and local surface deviations are compared against both the reference and surrounding areas to flag anomalous parts and localize defects. Because real 3D scans often contain noise and slight alignment errors, we also use degraded normal templates and synthetic defects to calibrate the scores, reducing false alarms without requiring real defect data. AR-PFlowAD has been validated on both real-scanned and synthetic 3D point cloud benchmarks. The alignment step achieves high accuracy on both benchmarks, though it adds preprocessing time. In addition, each product category currently requires its own model. Future work will focus on faster alignment and multi-category inspection.
\end{abstract}}


\section{Introduction}
\label{sec:introduction}

\IEEEPARstart{A}{nomaly} detection is essential for ensuring the quality of industrial products~\cite{yao2024prior,yao2025rethinking}. 3D point clouds directly measure surface geometry and can reveal defects that are difficult to distinguish from appearance alone~\cite{ding20253d}. Because defects vary in type and location, anomalous samples are difficult and costly to collect. Point cloud anomaly detection therefore learns normal patterns from normal samples and identifies deviations in unseen objects at both the object level and the point level~\cite{liu2023real3d,li2024towards}.

Existing anomaly detection methods use different mechanisms to identify deviations from normality. Memory-based methods~\cite{liu2023real3d,zhao2025pointcore} compare test features with normal reference features, reconstruction-based methods~\cite{zhou2024r3d,wu2026geometry} measure discrepancies between inputs and their reconstructions, and flow-based methods~\cite{rudolph2021same,rudolph2022fully} estimate feature likelihoods under a learned normal distribution. Regardless of the scoring mechanism, detection accuracy ultimately depends on how clearly the input representation separates anomalous geometry from normal surface variations. Many approaches rely on point cloud encoders pretrained for general-purpose representation learning~\cite{yu2022point,pang2023masked} rather than anomaly detection~\cite{liu2023real3d,hoang2026efficient}. Because industrial scans differ substantially from pretraining corpora in object geometry, sampling density, and acquisition artifacts, this domain gap~\cite{tu2024self} weakens the sensitivity of pretrained features to subtle local defects.

To address this limitation, we propose AR-PFlowAD, a framework built around an anchor-guided local--context residual representation. A surface anomaly typically manifests as a geometric deviation from the normal surface, an inconsistency with its surrounding neighborhood, or both. After aligning each scan to a normal reference space, we establish fixed anchors and construct two representations from signed surface residuals at every anchor: a local residual distribution capturing direct deviations from the normal reference, and a local--context contrast distribution measuring how local residuals depart from neighboring anchor regions. Encoding geometric residuals directly in this representation provides stronger sensitivity to local anomalies and clearer separation from normal surfaces than conventional local descriptors and pretrained features.

Because the normal relationship between local residuals and contextual contrast varies across surface geometry, we design a position-aware parallel conditional flow model comprising two independently parameterized normalizing flows. Each flow estimates the normal conditional density of one representation given the other and the anchor position, evaluating cross-branch consistency from both views. Within each invertible block, cross-branch features and anchor positional encodings are injected into two coupling layers to capture both cross-branch dependencies and position-dependent surface variations.

Scan noise and residual alignment errors can increase anomaly scores even on normal surfaces. We therefore introduce an observation-aware score rectifier that combines branch flow scores with auxiliary geometric cues to predict nonnegative suppression amounts. Trained on degraded normal views and synthetic defect views while keeping the flows frozen, the rectifier suppresses degradation-induced inflation while preserving genuine defect responses prior to branch fusion for point-level localization and object-level detection.

AR-PFlowAD is evaluated on Real3D-AD and Anomaly-ShapeNet and achieves state-of-the-art performance on both benchmarks. The main contributions of this work are summarized as follows:
\begin{enumerate}
\item We propose AR-PFlowAD, an anchor-guided 3D anomaly detection framework that encodes signed surface residuals at fixed anchors into complementary local and contextual contrast distributions, avoiding the domain gap of pretrained encoders and improving sensitivity to defects.
\item We design position-aware parallel conditional normalizing flows that jointly model these complementary distributions, capturing the consistency between local surface deviations and surrounding contrast across varying surface geometries.
\item We introduce an observation-aware score rectifier to suppress false alarms from scan noise and alignment errors while preserving sensitivity to genuine defects.
\end{enumerate}

\begin{figure*}[!t]
    \centering
    \includegraphics[width=\textwidth]{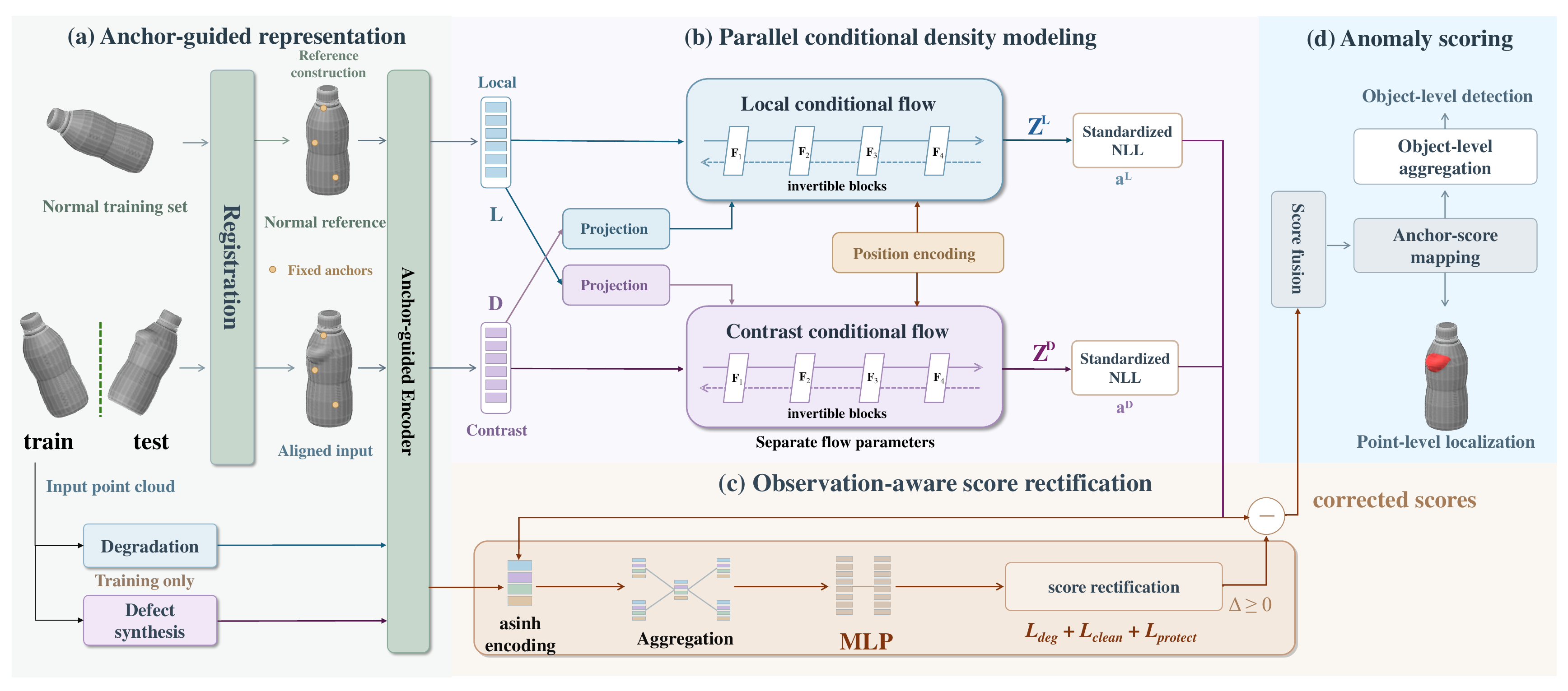}
    \caption{Overview of the proposed framework. (a) Anchor-guided local residual and local--context contrast representations, along with degraded and synthetic defect views for rectifier training. (b) Independently parameterized parallel conditional flows with cross-branch and positional conditioning. Reverse arrows indicate invertibility under fixed conditions. (c) Observation-aware score rectification using branch scores and geometric cues. (d) Anchor-level branch score fusion for point-level mapping and object-level aggregation.}
    \label{fig:framework}
\end{figure*}

\section{Related Work}

\subsection{Point Cloud Feature Representation}

Early point cloud representations relied on handcrafted descriptors to characterize local surface structures. FPFH~\cite{rusu2009fast} and SHOT~\cite{tombari2010unique} describe local geometry through statistics computed from point neighborhoods. Learning-based methods such as PointNet~\cite{qi2017pointnet} and PointNet++~\cite{qi2017pointnet++} enabled feature extraction directly from point sets. Later architectures further explored local feature aggregation and attention mechanisms for point cloud understanding, including DGCNN~\cite{wang2019dynamic} and Point Transformer~\cite{zhao2021point}. More recently, self-supervised models such as Point-BERT~\cite{yu2022point} and Point-MAE~\cite{pang2023masked} have learned transferable point cloud representations through pretraining.

Both handcrafted and learned features have been explored for point cloud anomaly detection. BTF~\cite{horwitz2023back} compares different 3D feature representations. Simple3D~\cite{cheng2026towards} employs multiscale local descriptors to characterize point cloud geometry, and DMMCNet~\cite{chen2026dmmcnet} introduces dynamic multiscale contrastive feature extraction for industrial point cloud defect detection. Recent studies have also investigated how to adapt representations to the requirements of anomaly detection. CASL~\cite{zha2026casl} incorporates curvature information into representation learning, and Hoang et al.~\cite{hoang2026efficient} adapt pretrained features to industrial point clouds. These studies highlight the importance of learning representations that distinguish anomalous patterns from normal variations.

\subsection{3D Point Cloud Anomaly Detection}

Many 3D anomaly detection methods identify anomalies by comparing test samples with normal references~\cite{cao2024complementary,cheng2025multimodal}. Reg3D-AD~\cite{liu2023real3d} aligns point clouds to a normal reference space and constructs a feature memory bank for anomaly detection. PointCore~\cite{zhao2025pointcore} combines local coordinates and learned features in a unified memory bank. Other methods organize comparisons around representative locations. Template3D-AD~\cite{liu2025template3d} uses center points to establish local comparisons, while 3DKeyAD~\cite{wang20263dkeyad} employs keypoints to compare local regions with normal prototypes. The effectiveness of these methods depends on the construction of normal references, the quality of spatial alignment, and the representations used for comparison.

Another line of work detects anomalies by reconstructing normal structures. IMRNet~\cite{li2024towards} combines geometry-aware sampling with masked point-patch reconstruction, while R3D-AD~\cite{zhou2024r3d} uses a diffusion process to recover normal geometry. AARD~\cite{wu2026geometry} further incorporates geometry-aligned perturbations and anomaly-aware references into diffusion-based reconstruction. PASDF~\cite{zheng2025bridging} learns a pose-aware signed distance field to model normal geometry for anomaly localization and repair. Synthetic anomalies have also been used to provide additional training signals. For example, PO3AD~\cite{ye2025po3ad} generates surface perturbations and learns to predict point offsets for anomaly detection. Beyond category-specific methods, recent studies have explored unified frameworks for multi-category 3D anomaly detection~\cite{cheng2025boosting,kim2026semantically}. Zero-shot approaches have also been investigated to detect anomalies in target categories without category-specific training data~\cite{li2026back}. In addition, density estimation provides another way to model normality, as discussed in the following subsection.

\subsection{Normalizing Flow-Based Anomaly Detection}

Normalizing flows model probability distributions through sequences of invertible transformations, allowing likelihoods to be computed using the change-of-variables formula~\cite{rezende2015variational,kingma2018glow}. RealNVP~\cite{dinh2016density} introduced a coupling-based architecture that enables tractable density estimation. Flow-based models have since been applied to anomaly detection by learning the distribution of normal features. For image anomaly detection, CFLOW-AD~\cite{gudovskiy2022cflow} incorporates positional conditions into feature density estimation, while CS-Flow~\cite{rudolph2022fully} models features at multiple scales.

In 3D point clouds, normalizing flows have been applied to geometric processing tasks such as upsampling~\cite{mao2023puflow} and denoising~\cite{mao2022pdflow}, where invertible mappings model local surface geometry in latent space. In 3D anomaly detection, PCAD-Flow~\cite{pcadflow} incorporates local contextual information into conditional flow transformations to model normal point cloud features. AdvFlow3D-AD~\cite{jimenez2026alignment} combines point cloud registration with flow-based density estimation in a common reference space. These methods demonstrate the potential of conditional density modeling for 3D anomaly detection and highlight the roles of feature representation and spatial context in normality modeling. In contrast, our work models local residual and contextual contrast distributions at fixed anchors with parallel conditional flows.

\section{Method}

\subsection{Problem Formulation}

Given a set of normal training point clouds \(\mathcal{T}=\{P_m\}_{m=1}^{M}\) for an object category, the goal of point cloud anomaly detection is to identify anomalous objects and localize anomalous regions. Each training point cloud \(P_m\) consists of a set of 3D points sampled from a normal object. Only normal training samples are used to construct the normal reference and learn the model. Given a test point cloud \(Q=\{q_j\in\mathbb{R}^{3}\}_{j=1}^{N}\), the objective is to assign an anomaly score \(u_j\in\mathbb{R}\) to each point \(q_j\) and an object-level score \(S(Q)\in\mathbb{R}\) to the entire point cloud. The point-level scores are used to localize anomalous regions, while the object-level score is used to identify anomalous objects. Higher scores indicate stronger evidence of an anomaly. Point-level and object-level labels are used for evaluation and are not available to the model during training.

\subsection{Framework Overview}

Fig.~\ref{fig:framework} illustrates the proposed framework, which consists of four stages sharing a common representation pipeline. First, in Fig.~\ref{fig:framework}(a), each aligned point cloud is represented by signed residuals relative to a normal reference surface and organized at fixed anchors into a local residual distribution and a local--context contrast distribution. Second, in Fig.~\ref{fig:framework}(b), two independently parameterized conditional normalizing flows model the normal density of each representation given the other and the anchor position, producing standardized branch anomaly scores. Third, in Fig.~\ref{fig:framework}(c), an observation-aware rectifier combines the branch scores with auxiliary geometric cues to predict nonnegative suppression amounts that mitigate degradation-induced inflation. The flows are trained first on normal scans and then frozen while the rectifier is trained using clean, degraded, and synthetic defect views derived from normal templates. At inference, as shown in Fig.~\ref{fig:framework}(d), the rectified branch scores are fused at each anchor for point-level mapping and object-level aggregation.

\subsection{Anchor-Guided Local--Context Representation}

\subsubsection{Normal Reference and Fixed Anchors}

Unordered 3D scans lack point-to-point correspondence across instances because sampling density and visible surface coverage vary from scan to scan. To enable consistent local comparison within each object category, we align every input point cloud to a normal reference space using an iterative coarse-to-fine registration procedure adapted from PASDF~\cite{zheng2025bridging}, whose protocol is detailed in Appendix~\ref{sec:supp_registration}. During training, each normal sample serves in turn as the input, while the reference surface \(P_{\mathrm{ref}}\) is formed by concatenating 2048 farthest-point-sampled points from each of the remaining aligned normal training samples. This avoids matching a sample against itself and producing zero residuals. At inference, each test scan is aligned to the normal reference in the same space.

\begin{figure}[t]
    \centering
    \includegraphics[width=\columnwidth]{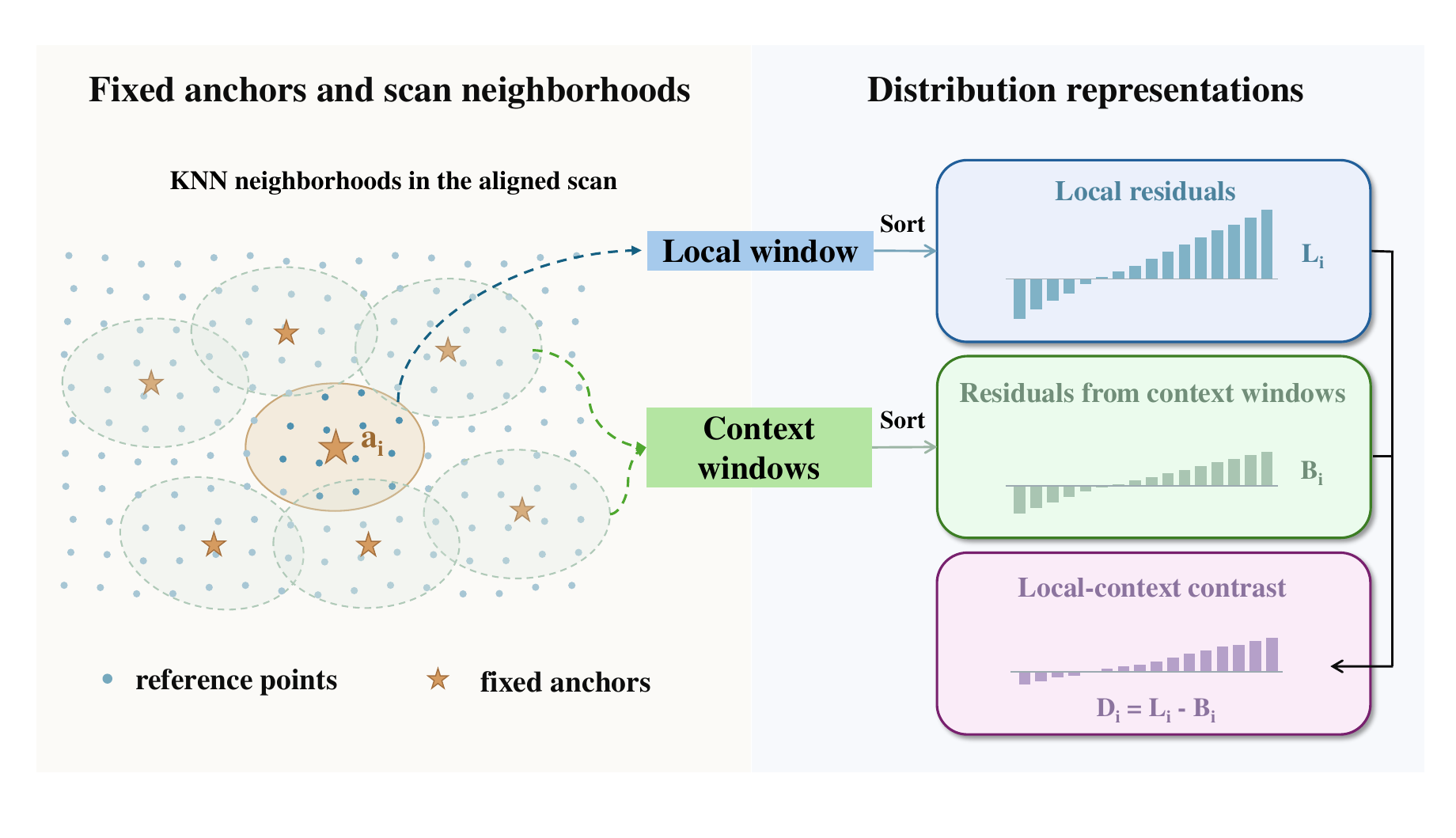}
    \caption{Illustration of the anchor-guided local--context
    representation. Fixed anchors organize local and context windows
    in the aligned point cloud. The residuals in the local window are
    sorted to form \(L_i\), while residuals from the context windows
    are pooled and summarized by quantiles to form \(B_i\). The
    local--context contrast is obtained as \(D_i=L_i-B_i\).}
    \label{fig:anchor_representation}
\end{figure}

In this aligned reference space, we sample a dense set of fixed anchors \(A=\{a_i\in\mathbb{R}^{3}\}_{i=1}^{N_A}\) on the reference surface and keep them fixed across both training and inference. Rather than attaching descriptors to irregular scan points, fixed anchors provide spatially aligned observation sites across all scans of a category, which allows subsequent models to learn position-dependent normal patterns at consistent surface locations. Let \(\widetilde{Q}=\{\widetilde q_j\}_{j=1}^{N}\) denote an aligned input point cloud. For each anchor \(a_i\), the index set of its \(K\) nearest scan points in \(\widetilde Q\) is defined as
\begin{equation}
\mathcal W_i^{K} = \operatorname{KNN}_{\mathrm{idx}}(a_i,\widetilde Q,K).
\end{equation}
As illustrated in Fig.~\ref{fig:anchor_representation}, these overlapping anchor-centered neighborhoods form a dense patch-level representation over the surface, organizing the local and context windows.

\subsubsection{Signed Residuals Relative to the Normal Reference}

Let \(P_{\mathrm{ref}}\) denote the reference point set used for residual computation. For each aligned scan point \(\widetilde q_j\), we find its nearest reference point \(r_j\) and project the displacement vector onto the estimated unit normal \(n_{r_j}\) at \(r_j\):
\begin{equation}
r_j = \arg\min_{r\in P_{\mathrm{ref}}} \|\widetilde q_j - r\|_2,
\qquad
s_j = (\widetilde q_j - r_j)^{\top} n_{r_j}.
\end{equation}
This signed normal residual captures two useful geometric cues for surface defect detection. First, it preserves the direction of deviation relative to the reference surface, distinguishing outward protrusions from inward dents. Second, projecting onto the surface normal captures normal-direction deviations and reduces sensitivity to tangential sampling shifts between the scan and the reference. Because single-point residuals remain sensitive to noise and alignment errors, we next organize them into local and contextual distributions at each anchor.

\subsubsection{Local Residual and Context Contrast Distributions}

At each anchor \(a_i\), the signed residuals of its \(K_l\) nearest scan points are sorted in ascending order to form the local residual distribution
\begin{equation}
L_i = \operatorname{sort}\bigl(\{s_j:j\in\mathcal W_i^{K_l}\}\bigr) \in \mathbb{R}^{K_l}.
\end{equation}
Sorting removes sensitivity to point ordering within the neighborhood while preserving the full shape of the local residual distribution, including extreme values caused by small localized defects.

To capture how local deviations relate to the surrounding surface, let \(\mathcal N_i\) denote the neighboring anchors of \(a_i\), excluding \(a_i\) itself. Collecting residuals from the \(K_b\)-point scan window of each neighboring anchor yields the background pool
\begin{equation}
\mathcal B_i = \biguplus_{u\in\mathcal N_i} \{s_j:j\in\mathcal W_u^{K_b}\},
\end{equation}
where \(\biguplus\) denotes multiset concatenation, so a scan point covered by multiple windows contributes more than once. We summarize \(\mathcal B_i\) with \(K_l\) linearly interpolated quantiles at levels \(\tau_k=(k-1)/(K_l-1)\) and define the local--context contrast distribution as
\begin{equation}
B_i = [Q_{\tau_1}(\mathcal B_i),\ldots,Q_{\tau_{K_l}}(\mathcal B_i)],
\qquad
D_i = L_i - B_i.
\end{equation}
Subtracting \(B_i\) from \(L_i\) compares local and surrounding residuals at matching quantile positions, so the two distributions play complementary roles. When a local region and its surrounding neighborhood share a similar residual offset, subtracting \(B_i\) reduces this shared shift and highlights changes specific to the local window. Conversely, when an anomaly extends into neighboring background windows, the contrast in \(D_i\) can weaken, whereas \(L_i\) still retains the direct residuals relative to the normal reference.

Before entering the flow models, both \(L_i\) and \(D_i\) are standardized channelwise using robust statistics estimated from normal training anchors:
\begin{equation}
\widehat X_i = \frac{X_i - \boldsymbol{\mu}_X}{\boldsymbol{\sigma}_X},
\qquad X \in \{L, D\},
\label{eq:input_normalization}
\end{equation}
where \(\boldsymbol{\mu}_X\) and \(\boldsymbol{\sigma}_X\) denote the channelwise median and scaled median absolute deviation, with division applied elementwise. Using robust statistics reduces the influence of occasional outlier residuals in normal training scans, and these statistics remain fixed during inference. The neighborhood sizes and other settings are detailed in the experimental section.

\subsection{Position-Aware Parallel Conditional Flows}

\subsubsection{Parallel Conditional Modeling}

At each anchor, \(\widehat L_i\) describes local deviations from the normal reference, and \(\widehat D_i\) describes their contrast against the surrounding surface. On normal objects, these two representations follow consistent relationships, while an anomaly can break this consistency from either view. Moreover, normal residual patterns vary across different parts of a 3D surface, such as flat areas, edges, and curved regions. To capture both the cross-branch dependence between \(\widehat L_i\) and \(\widehat D_i\) and its variation across surface locations, we construct two independently parameterized conditional normalizing flows.

Let \(c_i^L\) and \(c_i^D\) denote the cross-branch conditions derived from \(\widehat D_i\) and \(\widehat L_i\), respectively, and let \(e_i\) denote the positional encoding of anchor \(a_i\). The two parallel flows map their inputs to latent variables as
\begin{equation}
\begin{aligned}
z_i^L &= f_{\theta_L}(\widehat L_i,c_i^L,e_i), \\
z_i^D &= f_{\theta_D}(\widehat D_i,c_i^D,e_i).
\end{aligned}
\label{eq:bidirectional_flows}
\end{equation}
Here, \(f_{\theta_L}\) estimates the normal conditional density of local residuals given the surrounding contrast and anchor position, whereas \(f_{\theta_D}\) estimates the normal conditional density of the contextual contrast given the local residuals and anchor position. Conditioning on anchor position allows the flows to adapt the learned normal density to local surface geometry, while modeling both branches in parallel enables the framework to detect anomalies that violate either the local residual distribution or the contextual contrast distribution.

\begin{figure}[t]
    \centering
    \includegraphics[width=\linewidth]{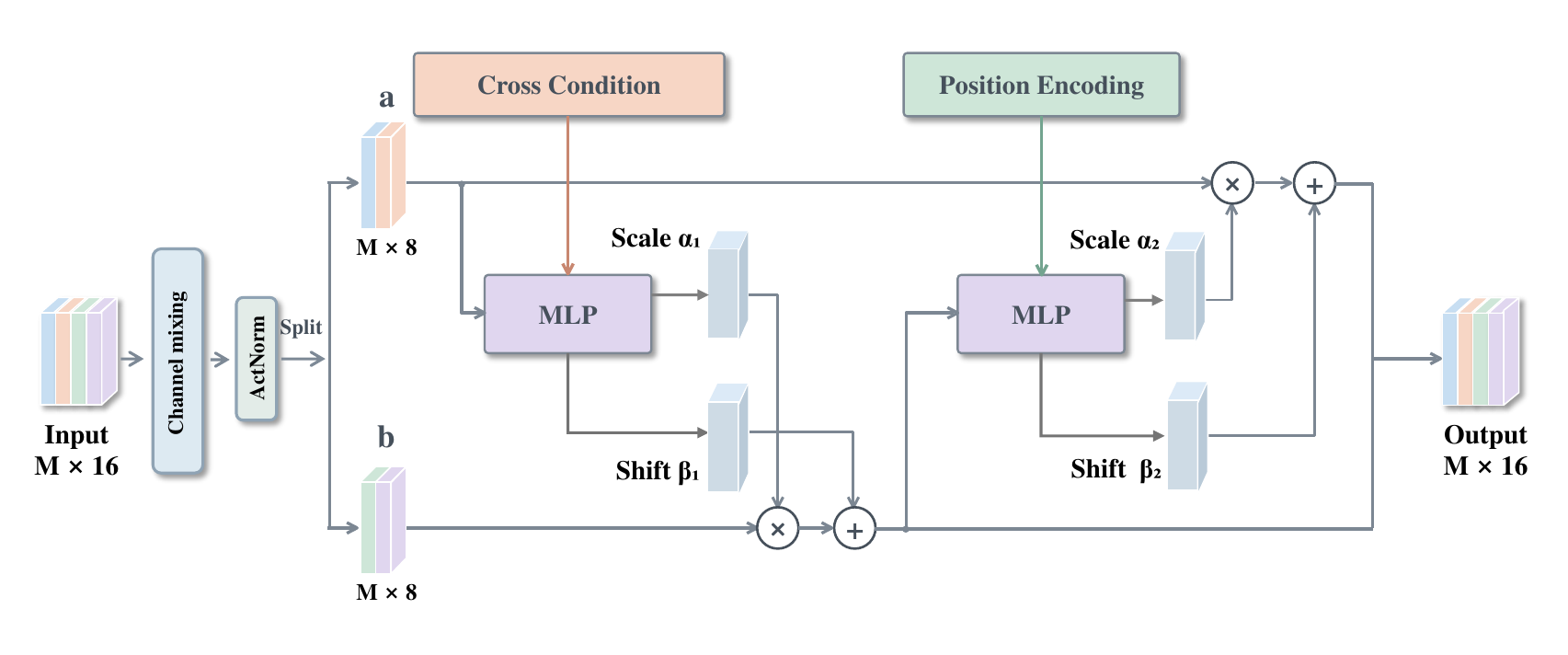}
    \caption{Architecture of an invertible flow block. The input
    features are processed by invertible channel mixing and ActNorm,
    followed by two conditional affine coupling layers. The first
    coupling layer is conditioned on the projected representation
    from the other branch. After channel reversal, the second coupling
    layer is conditioned on the anchor positional encoding. The
    transformed features are concatenated to produce the block output.}
    \label{fig:flow_block}
\end{figure}

\subsubsection{Dual-Condition Invertible Blocks}

To inject cross-branch information, the normalized input of each branch is projected into a condition vector for the other branch:
\begin{equation}
c_i^{L}=g_{D\rightarrow L}(\widehat D_i),
\qquad
c_i^{D}=g_{L\rightarrow D}(\widehat L_i),
\label{eq:cross_conditions}
\end{equation}
where \(g_{D\rightarrow L}\) and \(g_{L\rightarrow D}\) are projection networks with independent parameters. To incorporate anchor positions, each coordinate \(a_i\in\mathbb R^3\) is encoded using \(T\) logarithmically spaced frequencies \(\{\omega_t\}_{t=0}^{T-1}\):
\begin{equation}
e_i=\left[a_i,\left\{\sin(\omega_t a_i),
\cos(\omega_t a_i)\right\}_{t=0}^{T-1}\right],
\label{eq:anchor_encoding}
\end{equation}
where the sine and cosine functions are applied elementwise. Both flows share the same positional encoding \(e_i\) at each anchor.

Each flow stacks a sequence of invertible blocks with the same structure and independent parameters. As illustrated in Fig.~\ref{fig:flow_block}, each block applies invertible channel mixing, ActNorm, cross-branch conditional affine coupling, channel reversal, and position-conditioned affine coupling in sequence. Channel mixing combines information across quantile channels. Placing channel reversal between the two coupling layers updates both halves of the channels within each block, while applying cross-branch and positional conditions in separate layers.

In each conditional affine coupling layer, the input feature is split as \(h=(h_1,h_2)\), and the condition \(c\) is either the cross-branch condition or the anchor positional encoding. The layer outputs
\begin{equation}
y_1=h_1,
\qquad
y_2=(h_2-t)\odot\exp(-s),
\label{eq:conditional_coupling}
\end{equation}
where the scale \(s\) and translation \(t\) are given by
\begin{equation}
s = \phi_s\!\left(s_h(h_1)+s_c(c)\right),
\qquad
t = \phi_t\!\left(t_h(h_1)+t_c(c)\right).
\label{eq:coupling_parameters}
\end{equation}

Here, \(s_h\) and \(t_h\) transform the preserved channels \(h_1\), and \(s_c\) and \(t_c\) transform the condition \(c\). The bounding functions \(\phi_s\) and \(\phi_t\) limit the scale and translation values to keep training stable, and their exact forms are given in the implementation details. Because \(y_1=h_1\), each coupling layer is invertible under a fixed condition and has a triangular Jacobian, allowing exact likelihood computation. In Fig.~\ref{fig:flow_block}, this transformation is illustrated in the equivalent affine form \(y_2 = h_2 \odot \alpha + \beta\), where \(\alpha = \exp(-s)\) and \(\beta = -t \odot \exp(-s)\).

\subsubsection{Conditional Likelihood and Training Objective}

Both flows map their inputs to a \(K_l\)-dimensional standard Gaussian base distribution \(p_Z\). For \(X\in\{L,D\}\), let \(z_i^X=f_{\theta_X}(\widehat X_i,c_i^X,e_i)\). Holding the conditions \(c_i^X\) and \(e_i\) fixed, the change-of-variables formula gives the exact conditional log-likelihood
\begin{equation}
\begin{aligned}
\log p_{\theta_X}(\widehat X_i\mid c_i^X,e_i)
={}&\log p_Z(z_i^X) \\
&+\log\left|
\det\frac{\partial f_{\theta_X}}
{\partial\widehat X_i}
\right|,
\end{aligned}
\label{eq:conditional_likelihood}
\end{equation}
where the log-density of the \(K_l\)-dimensional standard Gaussian base distribution is
\begin{equation}
\log p_Z(z_i^X)
=-\frac{1}{2}\left(K_l\log(2\pi)+\|z_i^X\|_2^2\right).
\label{eq:gaussian_base_density}
\end{equation}

Let \(\mathcal I\) denote the set of paired anchor observations from normal training point clouds. The two flows and cross-branch projection networks are jointly trained by minimizing the joint conditional negative log-likelihood:
\begin{equation}
\begin{aligned}
\mathcal L_{\mathrm{flow}}
=-\frac{1}{|\mathcal I|}
\sum_{i\in\mathcal I}\big[
&\log p_{\theta_L}(\widehat L_i\mid c_i^L,e_i) \\
+{}&\log p_{\theta_D}(\widehat D_i\mid c_i^D,e_i)
\big].
\end{aligned}
\label{eq:bidirectional_loss}
\end{equation}
Minimizing \(\mathcal L_{\mathrm{flow}}\) assigns high conditional likelihood to normal local--context pairs at each anchor location. At inference, a departure from the learned relationship can increase the negative log-likelihood in either branch.

\begin{table*}[t]
\centering
\caption{Object-level anomaly detection on Real3D-AD (O-AUROC). The best and second-best results are shown in bold and underlined, respectively.}
\label{tab:real3d_object}
\resizebox{\textwidth}{!}{%
\begin{tabular}{@{}lccccccccccccc@{}}
\toprule
Method & Airplane & Car & Candy & Chicken & Diamond & Duck & Fish & Gemstone & Seahorse & Shell & Starfish & Toffees & Average \\
\midrule
BTF (Raw)~\cite{horwitz2023back} (2023) & 0.730 & 0.647 & 0.539 & 0.789 & 0.707 & 0.691 & 0.602 & 0.686 & 0.596 & 0.396 & 0.530 & 0.703 & 0.635 \\
BTF (FPFH)~\cite{horwitz2023back} (2023) & 0.520 & 0.560 & 0.630 & 0.432 & 0.545 & 0.784 & 0.549 & 0.648 & 0.779 & 0.754 & 0.575 & 0.462 & 0.603 \\
M3DM~\cite{10203503} (2023) & 0.434 & 0.541 & 0.552 & 0.683 & 0.602 & 0.433 & 0.540 & 0.644 & 0.495 & 0.694 & 0.551 & 0.450 & 0.552 \\
PatchCore (FPFH)~\cite{9879738} (2022) & \textbf{0.882} & 0.590 & 0.541 & 0.837 & 0.574 & 0.546 & 0.675 & 0.370 & 0.505 & 0.589 & 0.441 & 0.565 & 0.593 \\
PatchCore (Point-MAE)~\cite{9879738} (2022) & 0.726 & 0.498 & 0.663 & 0.827 & 0.783 & 0.489 & 0.630 & 0.374 & 0.539 & 0.501 & 0.519 & 0.585 & 0.594 \\
Reg3D-AD~\cite{liu2023real3d} (2023) & 0.716 & 0.697 & 0.685 & \underline{0.852} & 0.900 & 0.584 & 0.915 & 0.417 & 0.762 & 0.583 & 0.506 & 0.827 & 0.704 \\
IMRNet~\cite{li2024towards} (2024) & 0.762 & 0.711 & 0.755 & 0.780 & 0.905 & 0.517 & 0.880 & 0.674 & 0.604 & 0.665 & 0.674 & 0.774 & 0.725 \\
R3D-AD~\cite{zhou2024r3d} (2024) & 0.772 & 0.693 & 0.713 & 0.714 & 0.685 & \textbf{0.909} & 0.692 & 0.665 & 0.720 & 0.840 & 0.701 & 0.703 & 0.734 \\
Group3AD~\cite{10.1145/3664647.3680919} (2024) & 0.744 & 0.728 & 0.847 & 0.786 & 0.932 & 0.679 & 0.976 & 0.539 & 0.841 & 0.585 & 0.562 & 0.796 & 0.751 \\
PO3AD~\cite{ye2025po3ad} (2025) & 0.804 & 0.654 & 0.785 & 0.686 & 0.801 & 0.820 & 0.859 & 0.693 & 0.756 & 0.800 & 0.758 & 0.771 & 0.765 \\
PASDF~\cite{zheng2025bridging} (2025) & 0.628 & \underline{0.959} & 0.788 & 0.739 & 0.894 & 0.658 & \textbf{0.989} & 0.634 & \textbf{1.000} & \underline{0.850} & 0.617 & 0.866 & 0.802 \\
PCAD-Flow~\cite{pcadflow} (2026) & \underline{0.818} & 0.831 & 0.700 & 0.731 & \underline{0.984} & 0.690 & 0.980 & 0.658 & 0.914 & 0.777 & 0.672 & \underline{0.905} & 0.805 \\
Simple3D~\cite{cheng2026towards} (2026) & 0.765 & \textbf{0.981} & 0.651 & 0.826 & \textbf{1.000} & 0.778 & 0.912 & 0.704 & 0.930 & 0.514 & 0.696 & 0.888 & 0.804 \\
CASL~\cite{zha2026casl} (2026) & 0.808 & 0.799 & 0.848 & 0.657 & 0.976 & \underline{0.836} & 0.935 & \textbf{0.769} & 0.643 & 0.791 & \textbf{0.893} & \textbf{0.924} & \underline{0.823} \\
3DKeyAD~\cite{wang20263dkeyad} (2026) & 0.652 & 0.812 & \underline{0.875} & 0.794 & 0.959 & 0.764 & 0.963 & 0.520 & 0.982 & 0.799 & 0.592 & 0.904 & 0.801 \\
AdvFlow3D-AD~\cite{jimenez2026alignment} (2026) & 0.690 & 0.794 & 0.790 & 0.835 & 0.760 & 0.630 & \underline{0.986} & 0.578 & 0.820 & 0.564 & \underline{0.759} & 0.717 & 0.744 \\
\midrule
Ours & 0.811 & 0.810 & \textbf{0.886} & \textbf{0.869} & 0.975 & 0.740 & 0.964 & \underline{0.715} & \underline{0.997} & \textbf{0.912} & 0.721 & 0.902 & \textbf{0.858} \\
\bottomrule
\end{tabular}%
}
\end{table*}

\subsection{Observation-Aware Score Rectification}

Even after alignment, measurement noise, floating outliers, and residual alignment errors often inflate flow scores on normal regions and cause false alarms. Because a high flow score alone does not reveal whether it stems from a true geometric defect or from observation degradation, we introduce an observation-aware score rectifier to selectively suppress degradation-induced score inflation.

For anchor \(a_i\), let \(\boldsymbol{a}_i=(a_i^L,a_i^D)\) denote the standardized branch scores defined in Section~\ref{sec:anomaly_scoring}. To characterize the local observation alongside the flow outputs, we extract two auxiliary geometric cues within the local window of \(a_i\). The first is \(r_i\), the mean magnitude of the unnormalized point residuals, which retains the original residual scale after branch standardization. The second is \(\vartheta_i\), the local orientation cue measuring the surface normal discrepancy between the scan points and the reference surface. Combining these two geometric cues with the standardized branch scores gives the rectifier direct information on displacement scale and surface orientation when predicting score suppression. The rectifier input is formed as
\begin{equation}
\boldsymbol{h}_i=\operatorname{asinh}\!\left(
\left[\frac{a_i^L}{\gamma_a},\frac{a_i^D}{\gamma_a},
\frac{r_i}{\gamma_r},\frac{\vartheta_i}{\gamma_\vartheta}\right]\right),
\label{eq:rectifier_input}
\end{equation}
where \(\gamma_a\), \(\gamma_r\), and \(\gamma_\vartheta\) are scale factors, with \(\gamma_r\) and \(\gamma_\vartheta\) set to the medians over the combined clean and degraded training views. The elementwise \(\operatorname{asinh}\) mapping compresses extreme values while preserving small differences near zero. To incorporate local spatial context, we summarize the 16 nearest neighboring anchors in \(\mathcal N_i\) by computing the mean and maximum of both the branch-wise score maximum \(m_u = \max(a_u^L, a_u^D)\) and the residual magnitude \(r_u\) over \(u \in \mathcal N_i\). After applying the same scaling and \(\operatorname{asinh}\) mapping, these four neighborhood statistics are concatenated with \(\boldsymbol{h}_i\) to form an eight-dimensional input to an MLP, which predicts a two-dimensional output \(\boldsymbol d_i\). The rectified branch scores are then computed as
\begin{equation}
\boldsymbol{a}'_i=\boldsymbol{a}_i-\boldsymbol{\delta}_i,
\qquad
\boldsymbol{\delta}_i=\operatorname{softplus}(-\boldsymbol d_i).
\label{eq:score_rectification}
\end{equation}
Applied elementwise, the softplus function ensures that every entry of \(\boldsymbol{\delta}_i\) is nonnegative. The rectifier can therefore only lower scores, preventing it from creating new high anomaly responses on normal surfaces.

After training the flow models and cross-branch projectors on normal samples, we freeze their parameters so that the learned normal densities remain unchanged during rectifier training. Using only normal templates, we generate two types of training views to guide score rectification. Observation-degraded views apply scan-like perturbations such as Gaussian noise and floating outliers to normal templates, and each degraded view stays paired with its clean template to indicate where inflated normal scores should be suppressed. Synthetic defect views apply local normal-direction deformations to the template surface, providing anomalous regions where defect responses should be preserved, with full view generation details given in Appendix~\ref{sec:supp_rectification}. All clean, degraded, and synthetic defect views are processed independently through the shared representation and frozen flow models to obtain their branch scores.

Let \(\boldsymbol a_i^{\mathrm{c}}\) denote the fixed clean score vector from the frozen flows and \(\boldsymbol a_i^{\mathrm{deg}\prime}\) denote the rectified score vector of its degraded counterpart over the degraded-view anchors \(\mathcal I_{\mathrm{deg}}\). The degradation suppression loss is defined as
\begin{equation}
\mathcal L_{\mathrm{deg}}=
\frac{1}{|\mathcal I_{\mathrm{deg}}|}
\sum_{i\in\mathcal I_{\mathrm{deg}}}
\frac{w_i}{2}\sum_{X\in\{L,D\}}
\left(a_i^{\mathrm{deg}\prime X}-a_i^{\mathrm{c}X}\right)^2,
\label{eq:degradation_loss}
\end{equation}
where \(w_i=5\) if \(\max_{X\in\{L,D\}}(a_i^{\mathrm{deg} X}-a_i^{\mathrm{c} X})>1.0\) and \(w_i=1\) otherwise, assigning higher weight to anchors whose unrectified degraded score increases by more than \(1.0\) in either branch.
Because \(\boldsymbol{\delta}_i\) is nonnegative, minimizing \(\mathcal L_{\mathrm{deg}}\) pulls inflated degraded scores back toward their clean targets without raising scores that decreased under degradation.

To prevent excessive score suppression on normal surfaces or real defects, we add a clean-view regularization term and an edited-region protection term:
\begin{equation}
\begin{aligned}
\mathcal L_{\mathrm{clean}}
&=\frac{1}{|\mathcal I_{\mathrm{c}}|}
\sum_{i\in\mathcal I_{\mathrm{c}}}
\|\boldsymbol\delta_i^{\mathrm{c}}\|_2^2,\\
\mathcal L_{\mathrm{protect}}
&=\frac{1}{|\mathcal I_{\mathrm{edit}}|}
\sum_{i\in\mathcal I_{\mathrm{edit}}}
\|\boldsymbol\delta_i^{\mathrm{syn}}\|_2^2,
\end{aligned}
\label{eq:protection_losses}
\end{equation}
where \(\mathcal I_{\mathrm{c}}\) and \(\mathcal I_{\mathrm{edit}}\) denote the clean-view anchors and the edited anchors in synthetic defect views, and \(\boldsymbol\delta_i^{\mathrm{c}}\) and \(\boldsymbol\delta_i^{\mathrm{syn}}\) are their predicted suppression amounts. The overall rectification objective sums the three terms directly without extra weighting coefficients:
\begin{equation}
\mathcal L_{\mathrm{rect}}
=\mathcal L_{\mathrm{deg}}
+\mathcal L_{\mathrm{clean}}
+\mathcal L_{\mathrm{protect}}.
\label{eq:rectifier_loss}
\end{equation}

\begin{table*}[t]
\centering
\caption{Object-level anomaly detection on Anomaly-ShapeNet (O-AUROC). The best and second-best results in each column are shown in bold and underlined, respectively. \texttt{micro.}\ denotes \texttt{microphone0}.}
\label{tab:shapenet_object}
\scriptsize
\setlength{\tabcolsep}{1.5pt}

\begin{tabularx}{\textwidth}{@{}l *{14}{Y}@{}}
\toprule
Method & ashtray0 & bag0 & bottle0 & bottle1 & bottle3 & bowl0 & bowl1 & bowl2 & bowl3 & bowl4 & bowl5 & bucket0 & bucket1 & cap0 \\
\midrule
BTF (Raw)~\cite{horwitz2023back} (2023) & 0.578 & 0.410 & 0.597 & 0.510 & 0.568 & 0.564 & 0.264 & 0.525 & 0.385 & 0.664 & 0.417 & 0.617 & 0.321 & 0.668 \\
BTF (FPFH)~\cite{horwitz2023back} (2023) & 0.420 & 0.546 & 0.344 & 0.546 & 0.322 & 0.509 & 0.668 & 0.510 & 0.490 & 0.609 & 0.699 & 0.401 & 0.633 & 0.618 \\
M3DM~\cite{10203503} (2023) & 0.577 & 0.537 & 0.574 & 0.637 & 0.541 & 0.634 & 0.663 & 0.684 & 0.617 & 0.464 & 0.409 & 0.309 & 0.501 & 0.557 \\
PatchCore (FPFH)~\cite{9879738} (2022) & 0.587 & 0.571 & 0.604 & 0.667 & 0.572 & 0.504 & 0.639 & 0.615 & 0.537 & 0.494 & 0.558 & 0.469 & 0.551 & 0.580 \\
PatchCore (Point-MAE)~\cite{9879738} (2022) & 0.591 & 0.601 & 0.513 & 0.601 & 0.650 & 0.523 & 0.629 & 0.458 & 0.579 & 0.501 & 0.593 & 0.593 & 0.561 & 0.589 \\
CPMF~\cite{cao2024complementary} (2024) & 0.353 & 0.643 & 0.520 & 0.482 & 0.405 & 0.783 & 0.639 & 0.625 & 0.658 & 0.683 & 0.685 & 0.482 & 0.601 & 0.601 \\
Reg3D-AD~\cite{liu2023real3d} (2023) & 0.597 & 0.706 & 0.486 & 0.695 & 0.525 & 0.671 & 0.525 & 0.490 & 0.348 & 0.663 & 0.593 & 0.610 & 0.752 & 0.693 \\
IMRNet~\cite{li2024towards} (2024) & 0.671 & 0.660 & 0.552 & 0.700 & 0.640 & 0.681 & 0.702 & 0.685 & 0.599 & 0.676 & 0.710 & 0.580 & 0.771 & 0.737 \\
R3D-AD~\cite{zhou2024r3d} (2024) & 0.833 & 0.720 & 0.733 & 0.737 & 0.781 & 0.819 & 0.778 & 0.741 & 0.767 & 0.744 & 0.656 & 0.683 & 0.756 & 0.822 \\
PO3AD~\cite{ye2025po3ad} (2025) & \textbf{1.000} & 0.833 & 0.900 & 0.933 & 0.926 & 0.922 & 0.829 & 0.833 & 0.881 & \textbf{0.981} & 0.849 & 0.853 & 0.787 & 0.877 \\
PASDF~\cite{zheng2025bridging} (2025) & \textbf{1.000} & \underline{0.995} & \textbf{1.000} & \textbf{1.000} & \textbf{1.000} & \textbf{1.000} & \underline{0.948} & \textbf{1.000} & \textbf{1.000} & 0.933 & 0.912 & 0.968 & 0.775 & 0.852 \\
PCAD-Flow~\cite{pcadflow} (2026) & \textbf{1.000} & \textbf{1.000} & \textbf{1.000} & \textbf{1.000} & 0.981 & \textbf{1.000} & 0.926 & 0.989 & 0.941 & 0.930 & \textbf{0.965} & \underline{0.984} & \textbf{0.927} & \textbf{0.956} \\
Simple3D~\cite{cheng2026towards} (2026) & \underline{0.995} & 0.881 & \underline{0.976} & 0.951 & \textbf{1.000} & \textbf{1.000} & 0.830 & 0.711 & 0.911 & 0.730 & 0.863 & 0.959 & 0.790 & 0.852 \\
CASL~\cite{zha2026casl} (2026) & 0.943 & 0.948 & 0.957 & \underline{0.954} & \textbf{1.000} & \textbf{1.000} & 0.933 & \underline{0.993} & \underline{0.996} & \underline{0.944} & 0.888 & \textbf{0.990} & \underline{0.914} & \underline{0.948} \\
\midrule
Ours & \textbf{1.000} & \textbf{1.000} & \textbf{1.000} & \textbf{1.000} & \underline{0.987} & \underline{0.978} & \textbf{0.982} & 0.982 & 0.933 & 0.907 & \underline{0.923} & 0.959 & 0.870 & 0.926 \\
\bottomrule
\end{tabularx}

\vspace{1.5mm}

\begin{tabularx}{\textwidth}{@{}l *{14}{Y}@{}}
\toprule
Method & cap3 & cap4 & cap5 & cup0 & cup1 & eraser0 & headset0 & headset1 & helmet0 & helmet1 & helmet2 & helmet3 & jar0 & micro. \\
\midrule
BTF (Raw)~\cite{horwitz2023back} (2023) & 0.527 & 0.468 & 0.373 & 0.403 & 0.521 & 0.525 & 0.378 & 0.515 & 0.553 & 0.349 & 0.602 & 0.526 & 0.420 & 0.563 \\
BTF (FPFH)~\cite{horwitz2023back} (2023) & 0.522 & 0.520 & 0.586 & 0.586 & 0.610 & 0.719 & 0.520 & 0.490 & 0.571 & 0.719 & 0.542 & 0.444 & 0.424 & 0.671 \\
M3DM~\cite{10203503} (2023) & 0.423 & 0.777 & 0.639 & 0.539 & 0.556 & 0.627 & 0.577 & 0.617 & 0.526 & 0.427 & 0.623 & 0.374 & 0.441 & 0.357 \\
PatchCore (FPFH)~\cite{9879738} (2022) & 0.453 & 0.757 & 0.790 & 0.600 & 0.586 & 0.657 & 0.583 & 0.637 & 0.546 & 0.484 & 0.425 & 0.404 & 0.472 & 0.388 \\
PatchCore (Point-MAE)~\cite{9879738} (2022) & 0.476 & 0.727 & 0.538 & 0.610 & 0.556 & 0.677 & 0.591 & 0.627 & 0.556 & 0.552 & 0.447 & 0.424 & 0.483 & 0.488 \\
CPMF~\cite{cao2024complementary} (2024) & 0.551 & 0.553 & 0.697 & 0.497 & 0.499 & 0.689 & 0.643 & 0.458 & 0.555 & 0.589 & 0.462 & 0.520 & 0.610 & 0.509 \\
Reg3D-AD~\cite{liu2023real3d} (2023) & 0.725 & 0.643 & 0.467 & 0.510 & 0.538 & 0.343 & 0.537 & 0.610 & 0.600 & 0.381 & 0.614 & 0.367 & 0.592 & 0.414 \\
IMRNet~\cite{li2024towards} (2024) & 0.775 & 0.652 & 0.652 & 0.643 & 0.757 & 0.548 & 0.720 & 0.676 & 0.597 & 0.600 & 0.641 & 0.573 & 0.780 & 0.755 \\
R3D-AD~\cite{zhou2024r3d} (2024) & 0.730 & 0.681 & 0.670 & 0.776 & 0.753 & 0.890 & 0.738 & 0.795 & 0.757 & 0.720 & 0.633 & 0.707 & 0.838 & 0.762 \\
PO3AD~\cite{ye2025po3ad} (2025) & 0.859 & 0.792 & 0.670 & 0.871 & 0.833 & \underline{0.995} & 0.808 & 0.923 & 0.762 & 0.961 & 0.869 & 0.754 & 0.866 & 0.776 \\
PASDF~\cite{zheng2025bridging} (2025) & 0.649 & 0.646 & 0.853 & 0.971 & \underline{0.857} & 0.952 & \textbf{1.000} & 0.795 & 0.812 & 0.938 & 0.765 & 0.846 & \textbf{1.000} & \textbf{1.000} \\
PCAD-Flow~\cite{pcadflow} (2026) & \underline{0.867} & 0.856 & \textbf{0.916} & 0.933 & 0.843 & \textbf{1.000} & \textbf{1.000} & \textbf{1.000} & \textbf{0.930} & \textbf{1.000} & 0.768 & \textbf{0.942} & \textbf{1.000} & \textbf{1.000} \\
Simple3D~\cite{cheng2026towards} (2026) & \underline{0.867} & \underline{0.912} & 0.804 & \textbf{1.000} & 0.824 & \textbf{1.000} & \underline{0.982} & 0.957 & 0.690 & 0.719 & 0.754 & 0.655 & 0.905 & \textbf{1.000} \\
CASL~\cite{zha2026casl} (2026) & 0.821 & 0.772 & 0.554 & \underline{0.990} & 0.648 & \underline{0.995} & 0.836 & \underline{0.967} & 0.783 & 0.890 & \underline{0.881} & 0.861 & \underline{0.995} & \underline{0.981} \\
\midrule
Ours & \textbf{0.909} & \textbf{0.933} & \underline{0.888} & \textbf{1.000} & \textbf{0.986} & \textbf{1.000} & \textbf{1.000} & \textbf{1.000} & \underline{0.884} & \underline{0.976} & \textbf{0.904} & \underline{0.882} & \textbf{1.000} & \textbf{1.000} \\
\bottomrule
\end{tabularx}

\vspace{1.5mm}

\begin{tabularx}{\textwidth}{@{}l *{13}{Y}@{}}
\toprule
Method & shelf0 & tap0 & tap1 & vase0 & vase1 & vase2 & vase3 & vase4 & vase5 & vase7 & vase8 & vase9 & Average \\
\midrule
BTF (Raw)~\cite{horwitz2023back} (2023) & 0.164 & 0.525 & 0.573 & 0.531 & 0.549 & 0.410 & 0.717 & 0.425 & 0.585 & 0.448 & 0.424 & 0.564 & 0.493 \\
BTF (FPFH)~\cite{horwitz2023back} (2023) & 0.609 & 0.560 & 0.546 & 0.342 & 0.219 & 0.546 & 0.699 & 0.510 & 0.409 & 0.518 & 0.668 & 0.268 & 0.528 \\
M3DM~\cite{10203503} (2023) & 0.564 & 0.754 & 0.739 & 0.423 & 0.427 & 0.737 & 0.439 & 0.476 & 0.317 & 0.657 & 0.663 & 0.663 & 0.552 \\
PatchCore (FPFH)~\cite{9879738} (2022) & 0.494 & 0.753 & 0.766 & 0.455 & 0.423 & 0.721 & 0.449 & 0.506 & 0.417 & 0.693 & 0.662 & 0.660 & 0.568 \\
PatchCore (Point-MAE)~\cite{9879738} (2022) & 0.523 & 0.458 & 0.538 & 0.447 & 0.552 & 0.741 & 0.460 & 0.516 & 0.579 & 0.650 & 0.663 & 0.629 & 0.562 \\
CPMF~\cite{cao2024complementary} (2024) & 0.685 & 0.359 & 0.697 & 0.451 & 0.345 & 0.582 & 0.582 & 0.514 & 0.618 & 0.397 & 0.529 & 0.609 & 0.559 \\
Reg3D-AD~\cite{liu2023real3d} (2023) & 0.688 & 0.676 & 0.641 & 0.533 & 0.702 & 0.605 & 0.650 & 0.500 & 0.520 & 0.462 & 0.620 & 0.594 & 0.572 \\
IMRNet~\cite{li2024towards} (2024) & 0.603 & 0.676 & 0.696 & 0.533 & 0.757 & 0.614 & 0.700 & 0.524 & 0.676 & 0.635 & 0.630 & 0.594 & 0.661 \\
R3D-AD~\cite{zhou2024r3d} (2024) & 0.696 & 0.736 & \textbf{0.900} & 0.788 & 0.729 & 0.752 & 0.742 & 0.630 & 0.757 & 0.771 & 0.721 & 0.718 & 0.749 \\
PO3AD~\cite{ye2025po3ad} (2025) & 0.573 & 0.745 & 0.681 & 0.858 & 0.742 & 0.952 & 0.821 & 0.675 & 0.852 & \underline{0.966} & 0.739 & 0.830 & 0.839 \\
PASDF~\cite{zheng2025bridging} (2025) & 0.713 & \underline{0.882} & 0.793 & \textbf{1.000} & \textbf{0.929} & \textbf{1.000} & 0.806 & \textbf{0.912} & \textbf{1.000} & \textbf{1.000} & \underline{0.924} & 0.836 & \underline{0.900} \\
PCAD-Flow~\cite{pcadflow} (2026) & 0.788 & \underline{0.882} & \textbf{0.900} & \underline{0.992} & \textbf{0.929} & \textbf{1.000} & \textbf{0.933} & 0.858 & \textbf{1.000} & \textbf{1.000} & 0.900 & \textbf{0.964} & \textbf{0.945} \\
Simple3D~\cite{cheng2026towards} (2026) & 0.748 & 0.703 & 0.596 & 0.954 & 0.824 & 0.871 & 0.812 & \underline{0.864} & 0.962 & 0.895 & 0.855 & 0.815 & 0.860 \\
CASL~\cite{zha2026casl} (2026) & \textbf{0.832} & 0.761 & 0.563 & 0.838 & 0.890 & \underline{0.981} & \underline{0.930} & 0.821 & 0.714 & \textbf{1.000} & \textbf{0.933} & 0.818 & 0.887 \\
\midrule
Ours & \underline{0.803} & \textbf{0.927} & \underline{0.878} & \textbf{1.000} & \underline{0.924} & \textbf{1.000} & 0.861 & \underline{0.864} & \underline{0.995} & \textbf{1.000} & 0.852 & \underline{0.888} & \textbf{0.945} \\
\bottomrule
\end{tabularx}
\end{table*}

\subsection{Anomaly Scoring}
\label{sec:anomaly_scoring}

At inference, the conditional negative log-likelihood of branch \(X\in\{L,D\}\) at anchor \(a_i\) is \(\ell_i^X=-\log p_{\theta_X}(\widehat X_i\mid c_i^X,e_i)\). Because the two branches can produce likelihoods on different numerical scales, we standardize each branch using statistics estimated from normal training observations:
\begin{equation}
a_i^X=\frac{\ell_i^X-m_X}{v_X},
\label{eq:calibrated_branch_score}
\end{equation}
where \(m_X\) and \(v_X\) denote the median and robust scale of normal scores for branch \(X\), both kept fixed during inference. Bringing the two branches onto a comparable scale allows the rectified scores from \eqref{eq:score_rectification} to be fused directly at each anchor:
\begin{equation}
A_i=a_i^{L\prime}+a_i^{D\prime}.
\label{eq:anchor_score_fusion}
\end{equation}

To obtain point-level anomaly scores on the input scan, we map the fused anchor scores \(A_i\) to each evaluated point \(\widetilde q_j\) via inverse-square-distance interpolation. Let \(\mathcal I_j\) denote the index set of the nearest anchors used for \(\widetilde q_j\), and let \(d_{ij}=\|\widetilde q_j-a_i\|_2\). The point-level score is computed as
\begin{equation}
u_j =
\frac{\sum_{i\in\mathcal I_j} w_{ij} A_i}
     {\sum_{i\in\mathcal I_j} w_{ij}},
\qquad
w_{ij} \propto d_{ij}^{-2}.
\label{eq:anchor_to_point_interpolation}
\end{equation}
Because surface defects typically occupy only a small part of an object, the object-level anomaly score \(S(Q)\) is computed by averaging the top 1\% anchor scores.

\begin{table}[t]
    \centering
    \caption{Mean point-level AUROC on Anomaly-ShapeNet and Real3D-AD.
    The highest value in each column is shown in bold.
    Dashes indicate unavailable category-mean results.}
    \label{tab:benchmark_summary}
    \footnotesize
    \setlength{\tabcolsep}{3.5pt}
    \renewcommand{\arraystretch}{1.12}
    \begin{tabular}{@{}lcc@{}}
        \toprule
        Method & Anomaly-ShapeNet & Real3D-AD \\
        \midrule
        BTF (Raw)~\cite{horwitz2023back} (2023)             & 0.550 & 0.571 \\
        BTF (FPFH)~\cite{horwitz2023back} (2023)            & 0.628 & 0.733 \\
        M3DM~\cite{10203503} (2023)                         & 0.616 & 0.637 \\
        PatchCore (FPFH)~\cite{9879738} (2022)              & 0.580 & 0.577 \\
        PatchCore (Point-MAE)~\cite{9879738} (2022)         & 0.577 & 0.642 \\
        CPMF~\cite{cao2024complementary} (2024)             & 0.573 & 0.758 \\
        Reg3D-AD~\cite{liu2023real3d} (2023)                & 0.668 & 0.705 \\
        IMRNet~\cite{li2024towards} (2024)                  & 0.650 & ---   \\
        R3D-AD~\cite{zhou2024r3d} (2024)                    & ---   & 0.592 \\
        Group3AD~\cite{10.1145/3664647.3680919} (2024)      & ---   & 0.735 \\
        PO3AD~\cite{ye2025po3ad} (2025)                     & 0.898 & 0.650 \\
        PASDF~\cite{zheng2025bridging} (2025)               & 0.897 & 0.745 \\
        PCAD-Flow~\cite{pcadflow} (2026)                    & 0.952 & 0.857 \\
        Simple3D~\cite{cheng2026towards} (2026)             & 0.929 & 0.923 \\
        CASL~\cite{zha2026casl} (2026)                      & 0.899 & 0.882 \\
        3DKeyAD~\cite{wang20263dkeyad} (2026)               & ---   & 0.861 \\
        AdvFlow3D-AD~\cite{jimenez2026alignment} (2026)     & ---   & 0.747 \\
        \midrule
        Ours                                                & \textbf{0.964} & \textbf{0.941} \\
        \bottomrule
    \end{tabular}
\end{table}

\begin{table}[t]
\centering
\caption{Ablation results on Anomaly-ShapeNet and Real3D-AD.
PE denotes positional encoding. The full model includes score
rectification. The best result in each column is shown in bold.}
\label{tab:ablation_conditioning}
\scriptsize
\setlength{\tabcolsep}{3pt}
\renewcommand{\arraystretch}{1.15}
\begin{tabular}{@{}lcccc@{}}
\toprule
 & \multicolumn{2}{c}{Anomaly-ShapeNet}
 & \multicolumn{2}{c}{Real3D-AD} \\
\cmidrule(lr){2-3}\cmidrule(lr){4-5}
Configuration & O-AUROC & P-AUROC & O-AUROC & P-AUROC \\
\midrule
Dual flow, PE only
    & 0.9075 & 0.9496 & 0.7936 & 0.9388 \\
Dual flow, cross-branch only
    & 0.8832 & 0.9486 & 0.7696 & 0.9263 \\
Dual flow, no conditioning
    & 0.8822 & 0.9441 & 0.7732 & 0.9263 \\
Local flow only, with PE
    & 0.9018 & 0.9329 & 0.7679 & 0.9271 \\
Contrast flow only, with PE
    & 0.9021 & 0.9481 & 0.8028 & 0.9284 \\
Full model w/o rectification
    & 0.9277 & 0.9552 & 0.8212 & 0.9354 \\
\midrule
Full model
    & \textbf{0.9450} & \textbf{0.9642}
    & \textbf{0.8583} & \textbf{0.9406} \\
\bottomrule
\end{tabular}
\end{table}

\section{Experiments}

\subsection{Experimental Setup}

\textbf{Datasets.} We evaluate the proposed method on Real3D-AD~\cite{liu2023real3d} and Anomaly-ShapeNet~\cite{li2024towards}. Real3D-AD contains scanned point clouds from 12 object categories, whereas Anomaly-ShapeNet contains synthetically generated anomalies across 40 categories. Both datasets provide normal samples for training and normal and anomalous samples for testing. We train a separate model for each category. The degraded and synthetic defect views used to train the score rectifier are generated from the normal training samples, without using real anomaly annotations.

\textbf{Evaluation metrics.} We evaluate object-level anomaly detection and point-level anomaly localization using the area under the receiver operating characteristic curve (AUROC), denoted by O-AUROC and P-AUROC, respectively. O-AUROC measures the separation between anomalous and normal objects based on their object-level scores. P-AUROC measures the separation between anomalous and normal points based on their point-level scores. Higher values indicate better performance.

\textbf{Implementation details.} For each category, we sample \(N_A = 2048\) fixed anchors from a normal reference using farthest point sampling. We set \(K_l = 16\) for the local window and pool \(K_b = 16\) scan points from up to 16 neighboring anchors to compute the 16-quantile background distribution. Anchor positions are encoded with \(T = 4\) logarithmically spaced frequencies over \([1, 16]\). Each conditional flow contains four invertible blocks, with coupling scale and translation bounded by \(\phi_s(u) = \frac{1.2}{\pi}\arctan(u)\) and \(\phi_t(u) = 3\tanh(u/3)\). The flows are trained for 100 epochs using AdamW with a learning rate of \(3\times 10^{-4}\). For the score rectifier, \(\vartheta_i\) is the mean undirected normal angle between local scan points and their nearest reference points, \(\gamma_a\) is set to 3.0, and the MLP has two hidden layers with 16 units each. After freezing the flows, the rectifier is trained for 600 steps using AdamW with a learning rate of \(10^{-3}\). At inference, object-level scores average the top 1\% anchor scores, and point-level scores use inverse-square-distance interpolation over up to 8 nearest anchors. Main benchmark and ablation results use a fixed random seed of 42, and multi-seed stability is reported in Section~\ref{sec:efficiency_stability}. Details of rectifier training view generation are provided in Appendix~\ref{sec:supp_rectification}.

\begin{figure}[t]
    \centering
    \includegraphics[width=\columnwidth]{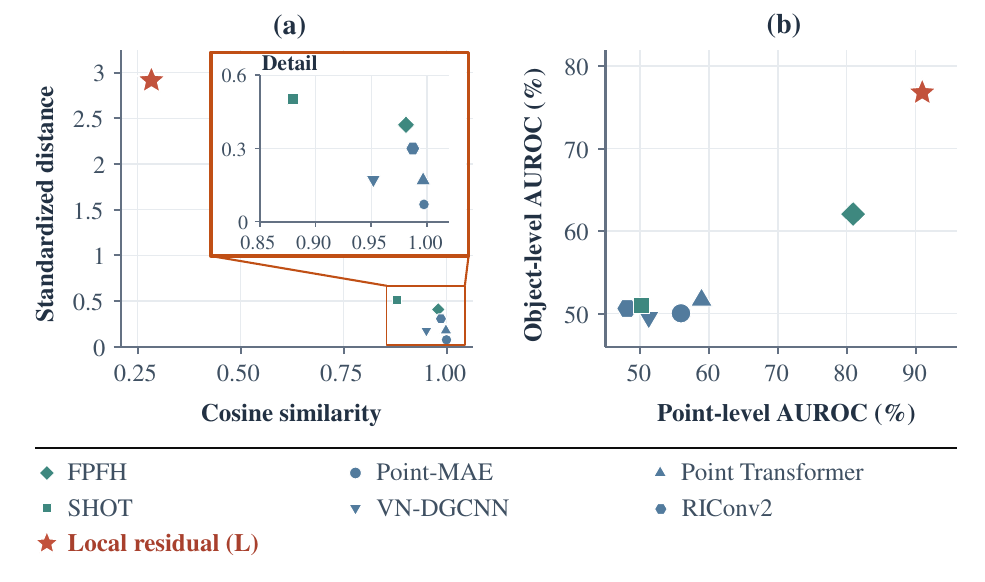}
    \caption{Comparison of input representations.
    (a) Feature response to synthetic deformations, measured by
    cosine similarity and standardized distance on edited points.
    (b) Object-level and point-level AUROC on Real3D-AD using the same nearest-neighbor scoring protocol. \(L\) denotes the proposed local
    residual distribution.}
    \label{fig:representation_analysis}
\end{figure}

\subsection{Comparison of Input Representations}
\label{sec:input_representation_comparison}

Fig.~\ref{fig:representation_analysis}(a) compares how each representation responds to synthetic local deformations across 128 normal--perturbed pairs from selected Anomaly-ShapeNet and Real3D-AD categories, while preserving one-to-one point correspondence. On the edited points, we measure the cosine similarity and channel-standardized distance before and after deformation. The local residual distribution shows the lowest cosine similarity and the largest standardized distance among the evaluated representations.

Fig.~\ref{fig:representation_analysis}(b) compares seven representations on all 12 categories of Real3D-AD using the same nearest-neighbor scoring protocol. The six baselines consist of conventional local descriptors FPFH~\cite{rusu2009fast} and SHOT~\cite{tombari2010unique}, pose-sensitive encoders Point-MAE~\cite{pang2023masked} and Point Transformer~\cite{zhao2021point}, and rotation-equivariant or invariant encoders VN-DGCNN~\cite{9711441} and RIConv2~\cite{10.1007/s11263-022-01601-z}. Because these baselines differ in pose sensitivity, all scans are first aligned to the reference frame for a fair comparison. The baseline features are then extracted from the aligned scan points, while \(L\) is built at fixed reference anchors. For each representation, we store normal training features in a category-wide bank and score each test feature by its standardized Euclidean distance to the nearest normal feature in the bank, without spatial location constraints or positional encoding, followed by identical point interpolation and top-1\% object aggregation. Under this evaluation protocol, the local residual distribution attains the highest object-level and point-level AUROC at 76.79\% and 91.71\%, respectively, exceeding FPFH by 14.42 and 11.17 percentage points. Although feature adaptation can improve pretrained features for industrial anomaly detection~\cite{tu2024self}, encoding anomaly-relevant deviations directly in the input representation already yields stronger separation.

\begin{figure*}[!t]
    \centering
    \includegraphics[width=\textwidth]{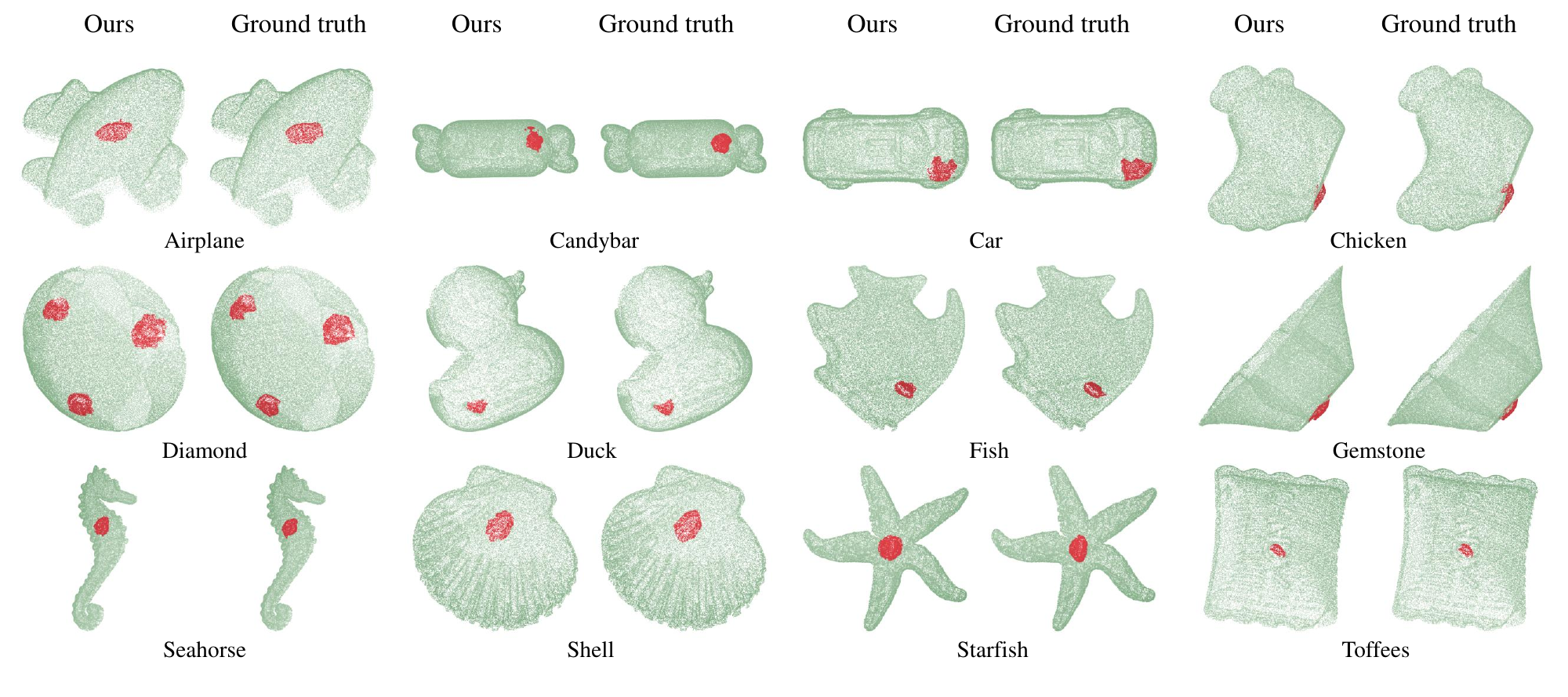}
    \caption{Qualitative point-level anomaly localization on Real3D-AD.
    For each example, the prediction of AR-PFlowAD is shown on the left
    and the ground-truth annotation on the right.
    Red indicates anomalous points and green indicates normal points.}
    \label{fig:real3d_qualitative}
\end{figure*}

\subsection{Comparison With Existing Methods}

We compare AR-PFlowAD with representative point cloud anomaly detection approaches, including BTF~\cite{horwitz2023back}, M3DM~\cite{10203503}, PatchCore~\cite{9879738}, CPMF~\cite{cao2024complementary}, Reg3D-AD~\cite{liu2023real3d}, IMRNet~\cite{li2024towards}, R3D-AD~\cite{zhou2024r3d}, Group3AD~\cite{10.1145/3664647.3680919}, PO3AD~\cite{ye2025po3ad}, PASDF~\cite{zheng2025bridging}, PCAD-Flow~\cite{pcadflow}, Simple3D~\cite{cheng2026towards}, CASL~\cite{zha2026casl}, 3DKeyAD~\cite{wang20263dkeyad}, and AdvFlow3D-AD~\cite{jimenez2026alignment}. Tables~\ref{tab:real3d_object} and~\ref{tab:shapenet_object} report category-wise object-level detection results on Real3D-AD and Anomaly-ShapeNet, respectively, and Table~\ref{tab:benchmark_summary} summarizes mean point-level localization performance on both datasets. Category-wise P-AUROC results are provided in Tables~\ref{tab:supp_shapenet_point} and~\ref{tab:supp_real3d_point} in Appendix~\ref{sec:supp_point_results}. All AUROC scores are reported on a scale from zero to one, with higher values indicating better performance.

On Real3D-AD, AR-PFlowAD achieves the highest average O-AUROC of 0.858 and the highest mean P-AUROC of 0.941, exceeding the strongest baselines CASL and Simple3D by 3.5 and 1.8 percentage points, respectively. Compared with the flow-based baseline PCAD-Flow, AR-PFlowAD improves O-AUROC by 5.3 percentage points and P-AUROC by 8.4 percentage points. At the category level, it ranks first in O-AUROC on Candy, Chicken, and Shell, reaching 0.912 on Shell, and achieves 0.997 on Seahorse. These gains reflect the combined benefits of residual-distribution modeling and observation-aware score rectification.

On Anomaly-ShapeNet, AR-PFlowAD attains an average O-AUROC of 0.945, matching PCAD-Flow for the highest object-level score and outperforming all other compared methods. For point-level localization, it reaches a mean P-AUROC of 0.964, exceeding the strongest baseline PCAD-Flow by 1.2 percentage points, with scores above 0.99 on categories such as bottle0, cup0, and vase2.

Fig.~\ref{fig:real3d_qualitative} shows qualitative localization results on Real3D-AD, and visualizations for all 40 Anomaly-ShapeNet categories are included in Figs.~\ref{fig:supp_shapenet_visuals} and~\ref{fig:supp_shapenet_visuals_part2} in Appendix~\ref{sec:supp_shapenet_visuals}.

\begin{figure}[t]
    \centering
    \includegraphics[width=\columnwidth]{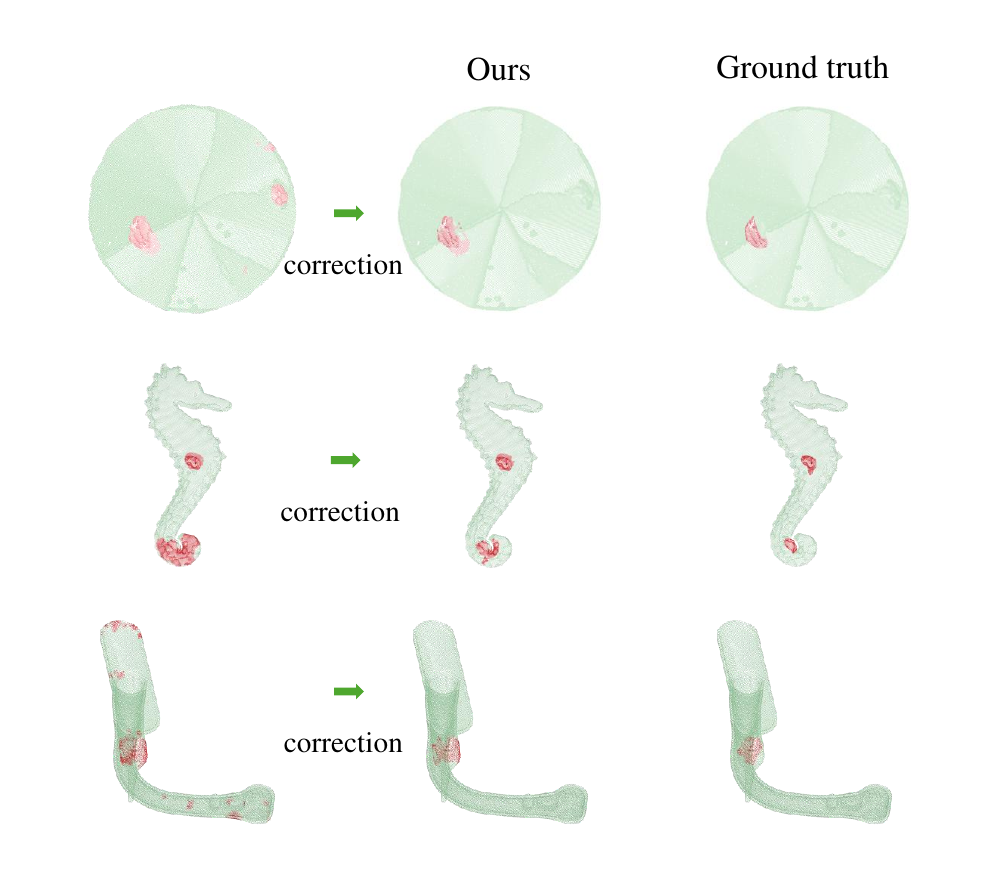}
    \caption{Qualitative comparison of point-level anomaly maps before and after score rectification on Real3D-AD and Anomaly-ShapeNet scans, alongside ground-truth annotations.}
    \label{fig:rectification_qualitative}
\end{figure}

\begin{table}[t]
    \centering
    \caption{Ablation of the number of invertible blocks per flow branch. The best result in each column is shown in bold.}
    \label{tab:flow_depth}
    \scriptsize
    \setlength{\tabcolsep}{4pt}
    \renewcommand{\arraystretch}{1.15}
    \begin{tabular}{@{}ccccc@{}}
        \toprule
         & \multicolumn{2}{c}{Real3D-AD}
         & \multicolumn{2}{c}{Anomaly-ShapeNet} \\
        \cmidrule(lr){2-3}\cmidrule(lr){4-5}
        Blocks & P-AUROC & O-AUROC & P-AUROC & O-AUROC \\
        \midrule
        2 & 0.917 & 0.837 & 0.946 & 0.925 \\
        4 & \textbf{0.941} & \textbf{0.858} & \textbf{0.964} & \textbf{0.945} \\
        6 & 0.931 & 0.818 & 0.944 & 0.924 \\
        8 & 0.929 & 0.820 & 0.940 & 0.912 \\
        \bottomrule
    \end{tabular}
\end{table}

\subsection{Ablation Studies}

We investigate the effects of the two branch representations, their conditioning mechanisms, and score rectification on Anomaly-ShapeNet and Real3D-AD. Table~\ref{tab:ablation_conditioning} summarizes the results across all evaluated variants. We compare configurations using positional encoding (PE) only, cross-branch conditioning only, neither condition, and both conditions together. We also evaluate each branch individually with PE to assess the local and contrast representations on their own.

Between the two single-branch models, the contrast branch achieves higher AUROC than the local branch on both datasets, reaching 0.9481 P-AUROC on Anomaly-ShapeNet and 0.8028 O-AUROC on Real3D-AD compared with 0.9329 and 0.7679 for the local branch. Combining both branches with cross-branch conditioning and PE raises O-AUROC and P-AUROC to 0.9277 and 0.9552 on Anomaly-ShapeNet and 0.8212 and 0.9354 on Real3D-AD, showing that direct local deviations and contextual contrast provide complementary information.

Among the dual-branch variants, adding PE alone improves both O-AUROC and P-AUROC over the unconditioned model on both datasets. By contrast, cross-branch conditioning without PE produces mixed results across datasets and metrics. Combining both conditions improves O-AUROC over PE alone from 0.9075 to 0.9277 on Anomaly-ShapeNet and from 0.7936 to 0.8212 on Real3D-AD. At the point level, P-AUROC increases from 0.9496 to 0.9552 on Anomaly-ShapeNet, whereas on Real3D-AD it is 0.9354 compared with 0.9388 for PE alone. These results suggest that cross-branch conditioning is most effective when paired with spatial position, as the normal local--context relationship varies across surface locations.

Adding score rectification to the dual-conditioned model further improves every metric, reaching 0.9450 O-AUROC and 0.9642 P-AUROC on Anomaly-ShapeNet, and 0.8583 O-AUROC and 0.9406 P-AUROC on Real3D-AD. The gain is largest for object-level detection, where O-AUROC increases by 1.73 percentage points on Anomaly-ShapeNet and 3.71 percentage points on Real3D-AD, as suppressing inflated normal anchor scores directly benefits top-1\% object-level aggregation. Fig.~\ref{fig:rectification_qualitative} qualitatively illustrates the effect of score rectification, showing that inflated scores on normal surfaces are noticeably reduced while responses in annotated defect regions remain clear. Table~\ref{tab:flow_depth} further examines flow depth across two to eight invertible blocks per branch. Increasing the depth from two to four blocks improves both metrics on both datasets, whereas deeper flows with six or eight blocks slightly degrade performance, so four blocks per branch are used in our model.

\subsection{Efficiency, Registration Quality, and Stability}
\label{sec:efficiency_stability}

\begin{table}[t]
\centering
\caption{Computational efficiency and model size per category on a single NVIDIA Tesla V100 GPU. Inference times report per-scan means.}
\label{tab:efficiency}
\scriptsize
\setlength{\tabcolsep}{3.5pt}
\renewcommand{\arraystretch}{1.15}
\begin{tabular}{@{}lccc@{}}
\toprule
Dataset & Aligned Inference & End-to-End Time & Parameters \\
\midrule
Real3D-AD        & 261.4~ms & 5.04~s & 0.42M \\
Anomaly-ShapeNet & 144.1~ms & 1.71~s & 0.42M \\
\bottomrule
\end{tabular}
\end{table}

\begin{table}[t]
\centering
\caption{Registration quality on Real3D-AD and Anomaly-ShapeNet. Fitness uses a distance threshold of 0.012. Inlier RMSE, P50, and P95 report medians across scans.}
\label{tab:registration_quality}
\scriptsize
\setlength{\tabcolsep}{3pt}
\renewcommand{\arraystretch}{1.15}
\begin{tabular}{@{}lcccc@{}}
\toprule
Dataset & Fitness (Mean / Med.) & RMSE & P50 & P95 \\
\midrule
Real3D-AD        & 96.04\% / 98.55\% & 0.00546 & 0.00471 & 0.00970 \\
Anomaly-ShapeNet & 99.63\% / 99.92\% & 0.00298 & 0.00275 & 0.00475 \\
\bottomrule
\end{tabular}
\end{table}

\begin{table}[t]
\centering
\caption{Stability of AR-PFlowAD across three random seeds on Anomaly-ShapeNet and Real3D-AD. Mean and sample standard deviation are reported in the last row.}
\label{tab:multi_seed}
\scriptsize
\setlength{\tabcolsep}{4pt}
\renewcommand{\arraystretch}{1.15}
\begin{tabular}{@{}lcccc@{}}
\toprule
 & \multicolumn{2}{c}{Anomaly-ShapeNet} & \multicolumn{2}{c}{Real3D-AD} \\
\cmidrule(lr){2-3}\cmidrule(lr){4-5}
Seed & O-AUROC & P-AUROC & O-AUROC & P-AUROC \\
\midrule
7   & 0.942 & 0.962 & 0.860 & 0.943 \\
42  & 0.945 & 0.964 & 0.858 & 0.941 \\
101 & 0.943 & 0.961 & 0.858 & 0.941 \\
\midrule
Mean $\pm$ Std & 0.943 $\pm$ 0.002 & 0.962 $\pm$ 0.002 & 0.859 $\pm$ 0.001 & 0.942 $\pm$ 0.001 \\
\bottomrule
\end{tabular}
\end{table}

\textbf{Computational efficiency.} Table~\ref{tab:efficiency} summarizes per-scan inference time and model size on a single NVIDIA Tesla V100 GPU. Starting from an aligned point cloud, the scoring pipeline covers anchor-guided representation, parallel flow scoring, score rectification, point-score mapping, and object-level aggregation, taking an average of 261.4~ms per scan on Real3D-AD and 144.1~ms on Anomaly-ShapeNet. When rigid registration is included, the mean end-to-end inference time is 5.04~s on Real3D-AD and 1.71~s on Anomaly-ShapeNet. Comparing these two timings indicates that iterative registration accounts for most of the end-to-end runtime, whereas AR-PFlowAD itself remains compact with 0.42M learnable parameters per category. Training a category-specific model takes approximately 13~min on average.

\textbf{Registration quality.} Because AR-PFlowAD computes signed residuals in the aligned reference space, we evaluate registration quality directly using nearest-neighbor distances from aligned scan points to the reference template. Fitness denotes the fraction of points within a distance threshold of 0.012, RMSE denotes the median inlier root-mean-square distance, and P50 and P95 denote the median 50th- and 95th-percentile distances across all sampled points. As reported in Table~\ref{tab:registration_quality}, registration achieves high alignment accuracy on both datasets, with median fitness reaching 98.55\% on Real3D-AD and 99.92\% on Anomaly-ShapeNet. The slightly larger P95 distance on Real3D-AD is expected for real-world scans compared with synthetic point clouds.

\textbf{Multi-seed stability.} To verify that the reported results are not sensitive to random initialization, we repeat training and evaluation with random seeds 7, 42, and 101. As shown in Table~\ref{tab:multi_seed}, AR-PFlowAD exhibits low variance across all metrics, achieving mean O-AUROC and P-AUROC of 0.943 $\pm$ 0.002 and 0.962 $\pm$ 0.002 on Anomaly-ShapeNet, and 0.859 $\pm$ 0.001 and 0.942 $\pm$ 0.001 on Real3D-AD. The standard deviation does not exceed 0.002 on either dataset, confirming consistent performance across runs.

\section{Conclusion}

In this paper, we presented AR-PFlowAD for industrial 3D point cloud anomaly detection and localization. At fixed reference anchors, the framework builds a local residual distribution and a local--context contrast distribution directly from signed surface residuals. A position-aware parallel conditional flow model learns the normal relationships between these two representations across surface locations. An observation-aware score rectifier further suppresses inflated scores on degraded normal observations while preserving responses in defect regions. Experiments showed that the local residual representation separates normal and anomalous observations better than the compared pretrained features under the same nearest-neighbor evaluation protocol, and that score rectification improves both detection and localization metrics. On Real3D-AD and Anomaly-ShapeNet, AR-PFlowAD achieved object-level AUROCs of 0.858 and 0.945 and point-level AUROCs of 0.941 and 0.964, respectively.

Although the registration procedure achieves high alignment quality on both benchmarks, it still adds preprocessing time. In addition, AR-PFlowAD currently trains a separate model for each category. Future work will focus on faster alignment and multi-category anomaly detection.

\bibliographystyle{IEEEtran}
\bibliography{references}

\clearpage
\appendices
\setcounter{table}{0}
\setcounter{figure}{0}
\renewcommand{\thetable}{S\arabic{table}}
\renewcommand{\thefigure}{S\arabic{figure}}

\section{Rectifier Training View Generation}
\label{sec:supp_rectification}

To train the score rectifier using only normal templates, we construct three types of observation-degraded views to simulate common scan degradations: low and moderate Gaussian scan noise with standard deviations of \(0.002R\) and \(0.006R\), and 0.5\% floating outliers sampled around the object, where \(R\) denotes the object radius. Synthetic defect views are generated on normal templates downsampled to 2048 points via farthest point sampling, applying outward or inward displacements along the reference surface normal around a random anchor center. Four geometric defect families are used, covering isotropic round bumps and dents, anisotropic elongated ridges, ring-shaped profiles, and broad shallow deformations scaled relative to the anchor spacing.

\section{Registration Protocol}
\label{sec:supp_registration}

Before constructing the anchor-guided representation, each input point cloud is aligned to the normal reference using an iterative coarse-to-fine registration procedure from PASDF. In each round, FPFH descriptors are matched on downsampled point clouds and RANSAC estimates a coarse rigid transformation, which is refined on the original point clouds via point-to-point ICP. Alignment quality is then evaluated using the bidirectional Chamfer distance between the aligned point cloud and the reference. Registration stops once this distance falls below the current threshold or the maximum number of rounds is reached. Finally, the signed geometric residuals for the anchor-guided local--context representation are computed in the aligned reference space. We do not assume perfect registration, as residual alignment errors can still occur in practice, and all reported results are obtained directly under the alignment quality produced by this procedure.

\section{Category-Wise Point-Level Results}
\label{sec:supp_point_results}

This section expands the mean P-AUROC reported in the main text into category-wise results for AR-PFlowAD and the compared baselines. Each benchmark mean assigns equal weight to all categories. Baseline results are taken from the values reported in the corresponding papers.

\subsection{Anomaly-ShapeNet}

Table~\ref{tab:supp_shapenet_point} reports P-AUROC across all 40 categories of Anomaly-ShapeNet, with the category mean at the end of the final block. AR-PFlowAD achieves the highest mean P-AUROC of 0.964 and attains the best or tied-best score on 21 of the 40 categories. Lower P-AUROC values occur on a few categories, such as shelf0 at 0.846 and helmet2 at 0.897, followed by cap3 at 0.901 and cap4 at 0.918. On helmet2, cap3, and cap4, AR-PFlowAD still ranks first in O-AUROC in the main text, while the remaining gaps on these thin-walled or slender shapes may stem from less sharp residual separation near edges and boundaries.

\begin{table*}[tp]
\centering
\caption{Category-wise P-AUROC on Anomaly-ShapeNet. The 40 categories are presented in three blocks. The best and second-best results in each column are shown in bold and underlined, respectively. \texttt{micro.}\ denotes \texttt{microphone0}.}
\label{tab:supp_shapenet_point}
\scriptsize
\setlength{\tabcolsep}{1.5pt}
\renewcommand{\arraystretch}{1.02}
\begin{tabular*}{\linewidth}{@{\extracolsep{\fill}}l*{14}{c}@{}}
\toprule
Method & ashtray0 & bag0 & bottle0 & bottle1 & bottle3 & bowl0 & bowl1 & bowl2 & bowl3 & bowl4 & bowl5 & bucket0 & bucket1 & cap0 \\
\midrule
BTF (Raw) & 0.512 & 0.430 & 0.551 & 0.491 & 0.720 & 0.524 & 0.464 & 0.426 & 0.685 & 0.563 & 0.517 & 0.617 & 0.686 & 0.524 \\
BTF (FPFH) & 0.624 & 0.746 & 0.641 & 0.549 & 0.622 & 0.710 & 0.768 & 0.518 & 0.590 & 0.679 & 0.699 & 0.401 & 0.633 & 0.730 \\
M3DM & 0.577 & 0.637 & 0.663 & 0.637 & 0.532 & 0.658 & 0.663 & 0.694 & 0.657 & 0.624 & 0.489 & 0.698 & 0.699 & 0.531 \\
PatchCore (FPFH) & 0.597 & 0.574 & 0.654 & 0.687 & 0.512 & 0.524 & 0.531 & 0.625 & 0.327 & 0.720 & 0.358 & 0.459 & 0.571 & 0.472 \\
PatchCore (Point-MAE) & 0.495 & 0.674 & 0.553 & 0.606 & 0.653 & 0.527 & 0.524 & 0.515 & 0.581 & 0.501 & 0.562 & 0.586 & 0.574 & 0.544 \\
CPMF & 0.615 & 0.655 & 0.521 & 0.571 & 0.435 & 0.745 & 0.488 & 0.635 & 0.641 & 0.683 & 0.684 & 0.486 & 0.601 & 0.601 \\
Reg3D-AD & 0.698 & 0.715 & 0.886 & 0.696 & 0.525 & 0.775 & 0.615 & 0.593 & 0.654 & 0.800 & 0.691 & 0.619 & 0.752 & 0.632 \\
IMRNet & 0.671 & 0.668 & 0.556 & 0.702 & 0.641 & 0.781 & 0.705 & 0.684 & 0.599 & 0.576 & 0.715 & 0.585 & 0.774 & 0.715 \\
PO3AD & 0.962 & 0.949 & 0.912 & 0.844 & 0.880 & 0.978 & 0.914 & 0.918 & 0.935 & 0.967 & 0.941 & 0.755 & 0.899 & 0.957 \\
PASDF & 0.919 & 0.958 & 0.951 & \underline{0.926} & \underline{0.948} & 0.963 & 0.900 & 0.816 & 0.939 & 0.865 & 0.909 & \underline{0.875} & 0.824 & 0.948 \\
PCAD-Flow & \underline{0.964} & \underline{0.993} & \underline{0.994} & 0.912 & 0.943 & 0.970 & 0.936 & 0.949 & 0.928 & 0.960 & 0.958 & 0.793 & \textbf{0.968} & \underline{0.974} \\
Simple3D & 0.920 & 0.954 & 0.974 & 0.728 & 0.838 & \underline{0.988} & \underline{0.951} & 0.933 & \underline{0.993} & 0.929 & \textbf{0.979} & 0.725 & 0.921 & \textbf{0.988} \\
CASL & 0.887 & 0.968 & 0.853 & 0.862 & 0.914 & 0.958 & \textbf{0.975} & \textbf{0.982} & \textbf{0.998} & \textbf{0.996} & \underline{0.974} & 0.796 & 0.927 & \underline{0.974} \\
\midrule
Ours & \textbf{0.971} & \textbf{0.995} & \textbf{0.996} & \textbf{0.959} & \textbf{0.965} & \textbf{0.990} & 0.942 & \underline{0.956} & 0.986 & \underline{0.988} & 0.972 & \textbf{0.922} & \underline{0.947} & 0.973 \\
\bottomrule
\end{tabular*}

\vspace{1.5mm}

\begin{tabular*}{\linewidth}{@{\extracolsep{\fill}}l*{14}{c}@{}}
\toprule
Method & cap3 & cap4 & cap5 & cup0 & cup1 & eraser0 & headset0 & headset1 & helmet0 & helmet1 & helmet2 & helmet3 & jar0 & micro. \\
\midrule
BTF (Raw) & 0.687 & 0.469 & 0.373 & 0.632 & 0.561 & 0.637 & 0.578 & 0.475 & 0.504 & 0.449 & 0.605 & 0.700 & 0.423 & 0.583 \\
BTF (FPFH) & 0.658 & 0.524 & 0.586 & 0.790 & 0.619 & 0.719 & 0.620 & 0.591 & 0.575 & 0.749 & 0.643 & 0.724 & 0.427 & 0.675 \\
M3DM & 0.605 & 0.718 & 0.655 & 0.715 & 0.556 & 0.710 & 0.581 & 0.585 & 0.599 & 0.427 & 0.623 & 0.655 & 0.541 & 0.358 \\
PatchCore (FPFH) & 0.653 & 0.595 & 0.795 & 0.655 & 0.596 & 0.810 & 0.583 & 0.464 & 0.548 & 0.489 & 0.455 & 0.737 & 0.478 & 0.488 \\
PatchCore (Point-MAE) & 0.488 & 0.725 & 0.545 & 0.510 & 0.856 & 0.378 & 0.575 & 0.423 & 0.580 & 0.562 & 0.651 & 0.615 & 0.487 & 0.886 \\
CPMF & 0.551 & 0.553 & 0.551 & 0.497 & 0.509 & 0.689 & 0.699 & 0.458 & 0.555 & 0.542 & 0.515 & 0.520 & 0.611 & 0.545 \\
Reg3D-AD & 0.718 & 0.815 & 0.467 & 0.685 & 0.698 & 0.755 & 0.580 & 0.626 & 0.600 & 0.624 & 0.825 & 0.620 & 0.599 & 0.599 \\
IMRNet & 0.706 & 0.753 & 0.742 & 0.643 & 0.688 & 0.548 & 0.705 & 0.476 & 0.598 & 0.604 & 0.644 & 0.663 & 0.765 & 0.742 \\
PO3AD & 0.948 & 0.940 & 0.864 & 0.909 & 0.932 & 0.974 & 0.823 & 0.907 & 0.878 & 0.948 & \underline{0.932} & 0.846 & 0.871 & 0.810 \\
PASDF & 0.861 & 0.894 & 0.920 & 0.948 & 0.884 & 0.945 & 0.863 & 0.891 & 0.816 & 0.646 & 0.809 & 0.958 & 0.959 & 0.951 \\
PCAD-Flow & 0.932 & \underline{0.964} & \textbf{0.981} & \underline{0.981} & 0.854 & \underline{0.992} & \underline{0.973} & \underline{0.984} & \textbf{0.945} & \underline{0.976} & 0.905 & \textbf{0.982} & \underline{0.989} & \underline{0.965} \\
Simple3D & \underline{0.964} & \textbf{0.979} & 0.964 & 0.979 & \underline{0.937} & 0.970 & 0.936 & 0.958 & 0.902 & 0.902 & \textbf{0.947} & 0.928 & 0.978 & 0.964 \\
CASL & \textbf{0.971} & 0.949 & 0.669 & 0.980 & 0.797 & 0.876 & 0.770 & 0.909 & 0.923 & 0.882 & 0.929 & \underline{0.980} & 0.974 & 0.838 \\
\midrule
Ours & 0.901 & 0.918 & \underline{0.979} & \textbf{0.995} & \textbf{0.987} & \textbf{0.995} & \textbf{0.974} & \textbf{0.996} & \underline{0.932} & \textbf{0.985} & 0.897 & 0.978 & \textbf{0.997} & \textbf{0.968} \\
\bottomrule
\end{tabular*}

\vspace{1.5mm}

\begin{tabular*}{\linewidth}{@{\extracolsep{\fill}}l*{13}{c}@{}}
\toprule
Method & shelf0 & tap0 & tap1 & vase0 & vase1 & vase2 & vase3 & vase4 & vase5 & vase7 & vase8 & vase9 & Average \\
\midrule
BTF (Raw) & 0.464 & 0.527 & 0.564 & 0.618 & 0.549 & 0.403 & 0.602 & 0.613 & 0.585 & 0.578 & 0.550 & 0.564 & 0.550 \\
BTF (FPFH) & 0.619 & 0.568 & 0.596 & 0.642 & 0.619 & 0.646 & 0.699 & 0.710 & 0.429 & 0.540 & 0.662 & 0.568 & 0.628 \\
M3DM & 0.554 & 0.654 & 0.712 & 0.608 & 0.602 & 0.737 & 0.658 & 0.655 & 0.642 & 0.517 & 0.551 & 0.663 & 0.616 \\
PatchCore (FPFH) & 0.613 & 0.733 & 0.768 & 0.655 & 0.453 & 0.721 & 0.430 & 0.505 & 0.447 & 0.693 & 0.575 & 0.663 & 0.580 \\
PatchCore (Point-MAE) & 0.543 & 0.858 & 0.541 & 0.677 & 0.551 & 0.742 & 0.465 & 0.523 & 0.572 & 0.651 & 0.364 & 0.423 & 0.577 \\
CPMF & 0.783 & 0.458 & 0.657 & 0.458 & 0.486 & 0.582 & 0.582 & 0.514 & 0.651 & 0.504 & 0.529 & 0.545 & 0.573 \\
Reg3D-AD & 0.688 & 0.589 & 0.741 & 0.548 & 0.602 & 0.405 & 0.511 & 0.755 & 0.624 & 0.881 & 0.811 & 0.694 & 0.668 \\
IMRNet & 0.605 & 0.681 & 0.699 & 0.535 & 0.685 & 0.614 & 0.401 & 0.524 & 0.682 & 0.593 & 0.635 & 0.691 & 0.650 \\
PO3AD & 0.663 & 0.783 & 0.692 & \underline{0.955} & 0.882 & 0.978 & 0.884 & 0.902 & 0.937 & 0.982 & 0.950 & \underline{0.952} & 0.898 \\
PASDF & 0.865 & 0.884 & 0.902 & 0.944 & 0.797 & 0.956 & 0.868 & 0.899 & 0.915 & 0.959 & 0.909 & 0.863 & 0.897 \\
PCAD-Flow & 0.888 & \underline{0.968} & \textbf{0.967} & \textbf{0.987} & 0.909 & \underline{0.993} & 0.911 & 0.951 & \underline{0.970} & 0.980 & 0.928 & \textbf{0.953} & \underline{0.952} \\
Simple3D & \underline{0.901} & 0.857 & 0.811 & 0.934 & 0.807 & 0.986 & 0.910 & \textbf{0.985} & 0.966 & 0.990 & \underline{0.975} & 0.913 & 0.929 \\
CASL & \textbf{0.928} & 0.652 & 0.602 & 0.894 & \textbf{0.972} & 0.971 & \underline{0.931} & 0.913 & 0.732 & \underline{0.997} & \textbf{0.989} & 0.886 & 0.899 \\
\midrule
Ours & 0.846 & \textbf{0.969} & \underline{0.957} & \textbf{0.987} & \underline{0.962} & \textbf{0.999} & \textbf{0.955} & \underline{0.970} & \textbf{0.989} & \textbf{0.999} & 0.948 & 0.924 & \textbf{0.964} \\
\bottomrule
\end{tabular*}
\end{table*}

\subsection{Real3D-AD}

Table~\ref{tab:supp_real3d_point} reports P-AUROC across all 12 Real3D-AD categories. AR-PFlowAD reaches the highest mean P-AUROC of 0.941, ranking first on 6 categories and within the top two on 10 of the 12 categories. The lowest P-AUROC scores appear on Airplane at 0.859 and Gemstone at 0.878, where most baselines also achieve lower scores.

\begin{table*}[tp]
\centering
\caption{Category-wise P-AUROC on Real3D-AD. The best and second-best results in each column are shown in bold and underlined, respectively.}
\label{tab:supp_real3d_point}
\scriptsize
\setlength{\tabcolsep}{1.5pt}
\renewcommand{\arraystretch}{1.05}
\begin{tabular*}{\linewidth}{@{\extracolsep{\fill}}l*{13}{c}@{}}
\toprule
Method & Airplane & Car & Candy & Chicken & Diamond & Duck & Fish & Gemstone & Seahorse & Shell & Starfish & Toffees & Average \\
\midrule
BTF (Raw) & 0.564 & 0.647 & 0.735 & 0.609 & 0.563 & 0.601 & 0.514 & 0.597 & 0.520 & 0.489 & 0.392 & 0.623 & 0.571 \\
BTF (FPFH) & 0.738 & 0.708 & 0.864 & 0.735 & 0.882 & 0.875 & 0.709 & 0.891 & 0.512 & 0.571 & 0.501 & 0.815 & 0.733 \\
M3DM & 0.530 & 0.607 & 0.683 & 0.735 & 0.618 & 0.678 & 0.600 & 0.654 & 0.561 & 0.748 & 0.555 & 0.679 & 0.637 \\
PatchCore (FPFH) & 0.471 & 0.643 & 0.637 & 0.618 & 0.760 & 0.430 & 0.464 & 0.830 & 0.544 & 0.596 & 0.522 & 0.411 & 0.577 \\
PatchCore (Point-MAE) & 0.579 & 0.610 & 0.635 & 0.683 & 0.776 & 0.439 & 0.714 & 0.514 & 0.660 & 0.725 & 0.641 & 0.727 & 0.642 \\
CPMF & 0.618 & 0.836 & 0.734 & 0.559 & 0.753 & 0.719 & \textbf{0.988} & 0.449 & \underline{0.962} & 0.725 & 0.800 & 0.959 & 0.758 \\
Reg3D-AD & 0.631 & 0.718 & 0.724 & 0.676 & 0.835 & 0.503 & 0.826 & 0.545 & 0.817 & 0.811 & 0.617 & 0.759 & 0.705 \\
R3D-AD & 0.594 & 0.557 & 0.593 & 0.620 & 0.555 & 0.635 & 0.573 & 0.668 & 0.562 & 0.578 & 0.608 & 0.568 & 0.592 \\
Group3AD & 0.636 & 0.745 & 0.738 & 0.759 & 0.862 & 0.631 & 0.836 & 0.564 & 0.827 & 0.798 & 0.625 & 0.803 & 0.735 \\
PO3AD & 0.715 & 0.574 & 0.763 & 0.563 & 0.614 & 0.644 & 0.877 & 0.530 & 0.585 & 0.542 & 0.659 & 0.729 & 0.650 \\
PASDF & 0.777 & 0.802 & 0.546 & 0.768 & 0.699 & 0.782 & 0.837 & 0.654 & 0.887 & 0.648 & 0.703 & 0.838 & 0.745 \\
PCAD-Flow & 0.823 & 0.880 & 0.850 & 0.809 & 0.954 & 0.773 & 0.961 & 0.789 & 0.887 & \underline{0.884} & 0.721 & 0.949 & 0.857 \\
Simple3D & \textbf{0.881} & \textbf{0.992} & \underline{0.962} & 0.861 & \textbf{0.990} & \textbf{0.966} & 0.962 & \textbf{0.973} & 0.942 & 0.716 & \underline{0.858} & \underline{0.968} & \underline{0.923} \\
CASL & 0.842 & 0.905 & 0.932 & 0.713 & \underline{0.988} & 0.895 & 0.935 & \underline{0.916} & 0.814 & 0.873 & 0.839 & 0.937 & 0.882 \\
3DKeyAD & 0.788 & 0.838 & 0.935 & \underline{0.867} & 0.948 & 0.884 & 0.898 & 0.838 & 0.863 & 0.861 & 0.701 & 0.913 & 0.861 \\
AdvFlow3D-AD & 0.597 & 0.803 & 0.779 & 0.727 & 0.785 & 0.793 & 0.879 & 0.490 & 0.814 & 0.697 & 0.764 & 0.837 & 0.747 \\
\midrule
Ours & \underline{0.859} & \underline{0.937} & \textbf{0.967} & \textbf{0.896} & 0.969 & \underline{0.959} & \underline{0.985} & 0.878 & \textbf{0.986} & \textbf{0.950} & \textbf{0.927} & \textbf{0.975} & \textbf{0.941} \\
\bottomrule
\end{tabular*}
\end{table*}

\section{Qualitative Results on Anomaly-ShapeNet}
\label{sec:supp_shapenet_visuals}

\begin{figure*}[tp]
    \centering
    \includegraphics[width=\linewidth,height=0.84\textheight,keepaspectratio]{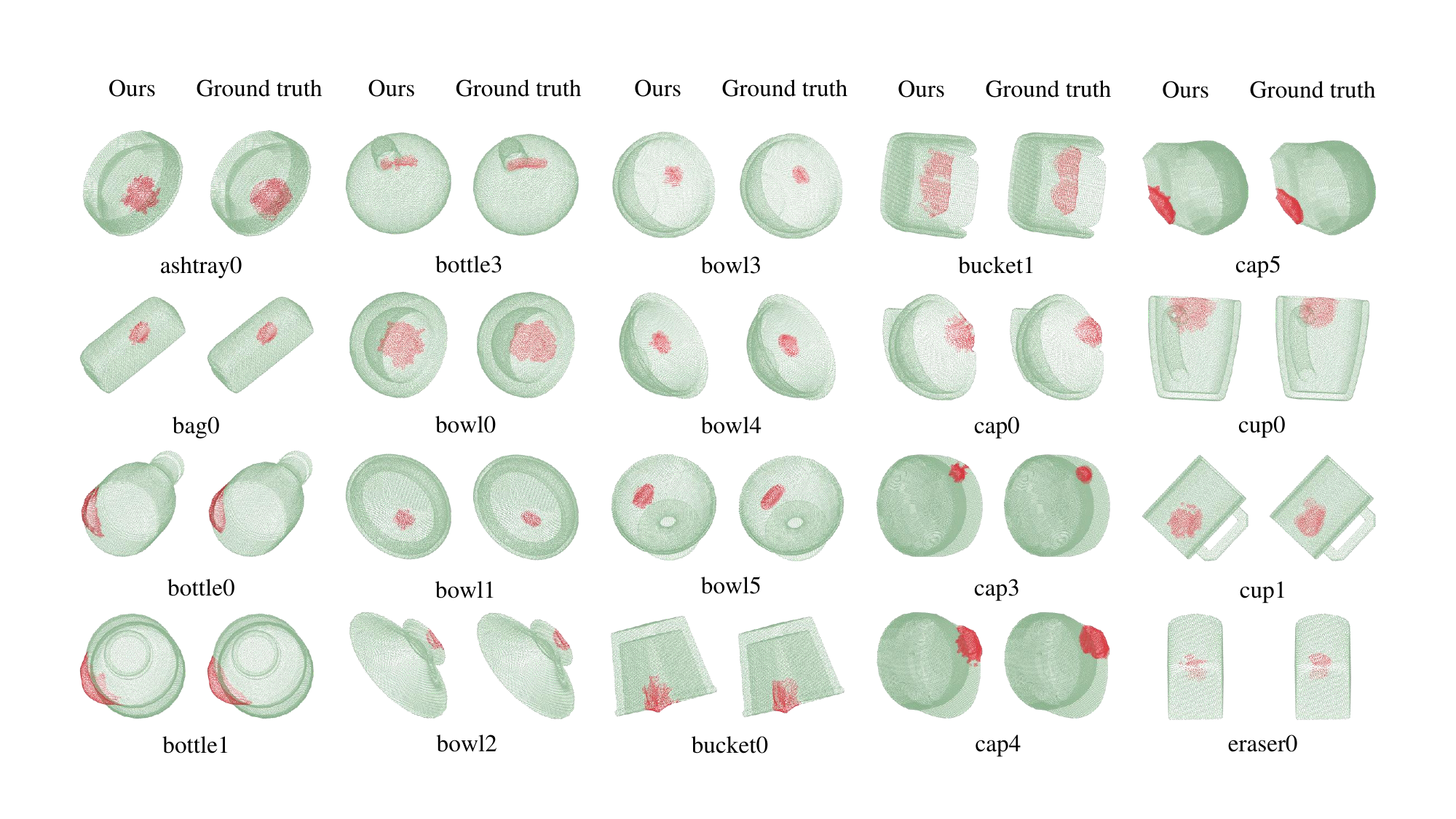}
    \caption{Qualitative point-level anomaly localization on Anomaly-ShapeNet (Part 1 of 2). Each pair shows the prediction of AR-PFlowAD on the left and the ground-truth annotation on the right.}
    \label{fig:supp_shapenet_visuals}
\end{figure*}

\begin{figure*}[tp]
    \centering
    \includegraphics[width=\linewidth,height=0.84\textheight,keepaspectratio]{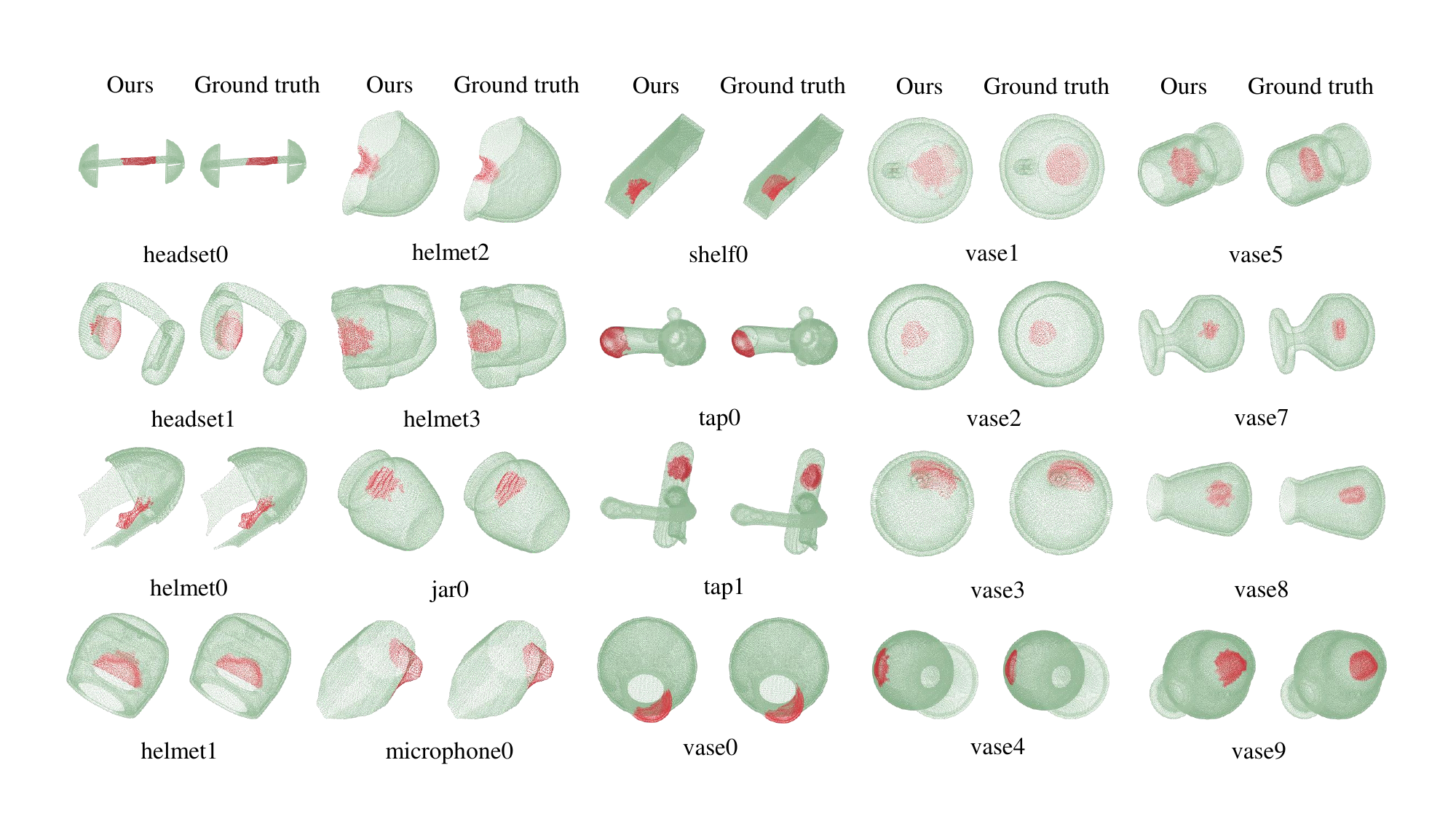}
    \caption{Qualitative point-level anomaly localization on Anomaly-ShapeNet (Part 2 of 2). Each pair shows the prediction of AR-PFlowAD on the left and the ground-truth annotation on the right.}
    \label{fig:supp_shapenet_visuals_part2}
\end{figure*}

Figs.~\ref{fig:supp_shapenet_visuals} and~\ref{fig:supp_shapenet_visuals_part2} show qualitative point-level localization results for all 40 Anomaly-ShapeNet categories, with 20 categories in each figure. Point-level scores are obtained from the fused anchor scores via inverse-square-distance interpolation. Across most categories, elevated anomaly scores align closely with the annotated defect regions while surrounding normal surfaces remain low.

\end{document}